\documentclass[10pt,twocolumn,letterpaper]{article}

\usepackage{array}
\usepackage{colortbl}
\usepackage{nicematrix}
\usepackage{multirow}
\usepackage{placeins}
\usepackage[pagenumbers]{cvpr} 

\definecolor{cvprblue}{rgb}{0.21,0.49,0.74}
\usepackage[pagebackref,breaklinks,colorlinks,allcolors=cvprblue]{hyperref}

\def\confName{CVPR}
\def\confYear{2027}

\title{Vicinal Diffusion Policy: Learning Diverse Robot Trajectories with Noise-Gated Action Neighborhoods}

\author{%
  Sumin Shim\textsuperscript{1,*}\quad
  Junseok Kim\textsuperscript{2,*}\quad
  Jiajun Li\textsuperscript{1}\quad
  Jae Won Cho\textsuperscript{2,$\dagger$}\\[3pt]
  \textsuperscript{1}Carnegie Mellon University\quad
  \textsuperscript{2}Konkuk University\\[3pt]
  {\small
    \textsuperscript{*}Equal contribution.\quad
    \textsuperscript{$\dagger$}Corresponding author.}%
}

\begin{document}

\twocolumn[{%
\renewcommand\twocolumn[1][]{#1}%
\maketitle
\begin{center}
  \centering
  \captionsetup{type=figure}
  \includegraphics[width=\textwidth]{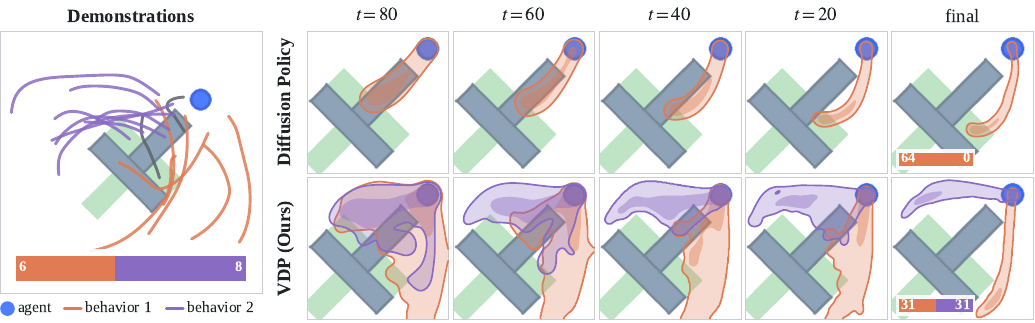}
  \captionof{figure}{%
    \textbf{Diffusion Policy collapses to one behavior even when demonstrations show two.}
    At a symmetric Push-T state, demonstrations from nearby states push the T in two ways (left).
    We show 64 predicted action chunks along the reverse process,
    from $t=80$ to the final output, colored by the mode of each sample's final output.
    All samples of Diffusion Policy follow one behavior from the start, while VDP samples
    separate into both behaviors as noise is removed.
    Bars count demonstrations and samples per behavior, excluding ambiguous ones.}
  \label{fig:teaser}
\end{center}%
}]

\begin{abstract}
Diffusion policies can represent multimodal action distributions, yet they often collapse to a single behavior even when demonstrations contain multiple valid behaviors.
One reason is that standard training pairs each observation with only its own action chunk, so alternative behaviors demonstrated under similar conditions are never presented as targets for that observation.
Our analysis of diffusion denoising shows that behavioral modes are selected at intermediate noise levels, followed by trajectory refinement at lower noise levels.
Building on this finding, we introduce Vicinal Diffusion Policy (VDP), which expands each observation's training targets with actions retrieved from demonstrations at nearby observations.  
Because neighboring actions do not always match the given observation exactly, VDP employs a noise-aware target gate that selectively uses neighboring actions as additional targets at high noise levels and progressively filters out those far from the original action as the noise level decreases.
As a training-time modification independent of the denoiser architecture, VDP can complement other diffusion policy frameworks without additional demonstrations or inference cost.
Across six simulated manipulation tasks, VDP recovers demonstrated behaviors that Diffusion Policy fails to reproduce on multimodal tasks, while improving its task success.
\end{abstract}
    
\section{Introduction}

Behavior cloning is a widely used approach to robot policy learning, enabling robots to acquire manipulation skills by imitating human demonstrations~\cite{zare2024survey, mandlekar2022whatmatters, zhao2023learning}.
These demonstrations often reflect multiple valid strategies for completing the same task, such as pushing an object from either side or completing subtasks in different orders~\cite{shafiullah2022bet, chi2023diffusion}.
A policy that captures this diversity can generate different valid action sequences for the same observation, rather than being constrained to a single fixed strategy.
Driven by this motivation, prior work has explored generative policies that can represent multimodal action distributions~\cite{florence2022implicit, lee2024vqbet, chi2023diffusion, hu2024adaflow}.
Among them, diffusion-based policies model actions through a conditional denoising diffusion process and have become a standard approach to visuomotor policy learning~\cite{chi2023diffusion, reuss2023goal, ze2024dp3, ma2024hdp, hou2025dita}.

However, this expressive capacity does not guarantee that a trained policy recovers multiple behaviors present in its demonstrations.
Recent studies report that generative policies show restricted multimodality for a given observation~\cite{pan2026much, he2026demystifying}.
We confirm this in Fig.~\ref{fig:teaser}, where Diffusion Policy concentrates on one behavior even when nearby demonstrations contain several.
One reason for this gap lies in the standard behavior cloning setup, where each observation is paired with a single action chunk~\cite{chia2026explicit}.
Under this one-to-one pairing, the denoising loss at each observation is computed only against that action, so the policy is never directly trained to produce a different behavior from the same observation.
As a result, a policy fit to such data tends to reproduce the one action paired with each observation, which is consistent with findings that diffusion policies largely memorize demonstrated actions~\cite{he2026demystifying}.
This suggests that limited supervision at each observation can make it difficult to learn diverse behaviors, even when policies can represent multimodal action distributions.

Prior approaches expand demonstration datasets through additional collection or generation~\cite{chia2026explicit, mandlekar2023mimicgen}, or retrieve relevant demonstrations during action execution~\cite{pari2022surprising, pfeifer2026difference}.
We instead take the actions demonstrated at nearby observations and use them directly as additional training targets for the current observation, without additional demonstrations or adding computation at inference.
However, these neighboring actions were demonstrated under slightly different scene configurations, so their exact trajectories do not necessarily match the current observation.
The challenge is therefore to use these actions to broaden behavioral supervision while preserving the trajectory precision that each observation requires.

\begin{figure}[t]
  \centering
  \includegraphics[width=\linewidth]{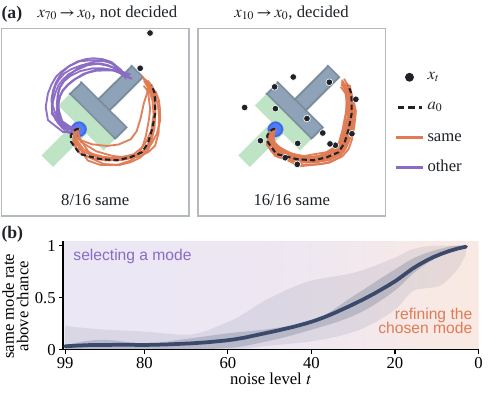}
  \caption{\textbf{Mode commitment during denoising in Diffusion Policy.}
    \textbf{(a) Procedure.}
    From an intermediate sample $x_t$ on the denoising trajectory of an action $a_0$, we resume denoising 16 times and label each result by the side from which it pushes the T.
    The results from $x_{70}$ split between the two modes, whereas those from $x_{10}$ all return to the mode of $a_0$.
    Most of $x_{70}$ lies outside the view.
    \textbf{(b) Results.}
    Rate of returning to the mode of $a_0$ above chance, over 12 multimodal states each on Push-T and Block Push.
    The line shows the mean, and the bands show the interquartile and full range.
    The rate stays near chance while noise dominates, rises at intermediate noise levels, and approaches one at low noise.}
  \vspace{-10pt}
  \label{fig:probe}
\end{figure}

To address this challenge, we explore how diffusion noise can help balance behavioral diversity and trajectory precision.
As shown in Fig.~\ref{fig:probe}, to identify where Diffusion Policy chooses its strategy, we take an intermediate sample $x_t$ along a denoising trajectory, resume denoising from it multiple times, and measure how often the result returns to the original mode.
We find that denoising gradually shifts from selecting a behavior to refining its details as noise decreases, consistent with prior analyses of diffusion models~\cite{ho2020denoising, choi2022perception, biroli2024dynamical}.
This suggests that at high noise, neighboring actions can teach the policy alternative behaviors even if their trajectories do not exactly match the current scene, as long as the mismatch is small relative to the noise~\cite{wei2026ambient}.
At lower noise levels, denoising becomes more sensitive to action discrepancies, requiring training targets that closely match the current observation.

We introduce \textbf{Vicinal Diffusion Policy (VDP)}, a training-time method that expands the action targets for each observation while preserving the precision.
For each training observation--action pair, which we call the anchor pair, VDP retrieves actions associated with nearby observations to construct a local candidate set.
A noise-aware target gate selects candidate actions according to their distance from the anchor action relative to the current noise level.
This admits diverse targets at high noise levels and progressively restricts supervision to actions close to the anchor action as noise decreases, giving each neighbor an adaptive denoising window.
The gated targets are then paired with Gaussian noise via optimal-transport matching.

Our contributions are as follows:
\begin{itemize}
    \item We introduce local action neighborhoods that explicitly expose each training observation to alternative behaviors demonstrated under similar conditions.
    \item We propose noise-aware target gate that provides diverse supervision at high noise and precise anchor supervision at low noise.
    \item We show that VDP substantially improves trajectory diversity while improving task performance across robotic manipulation benchmarks, including Push-T, Block Push and Kitchen.
\end{itemize}
\section{Related Work}

\begin{figure*}
  \centering
    \includegraphics[width=1\linewidth]{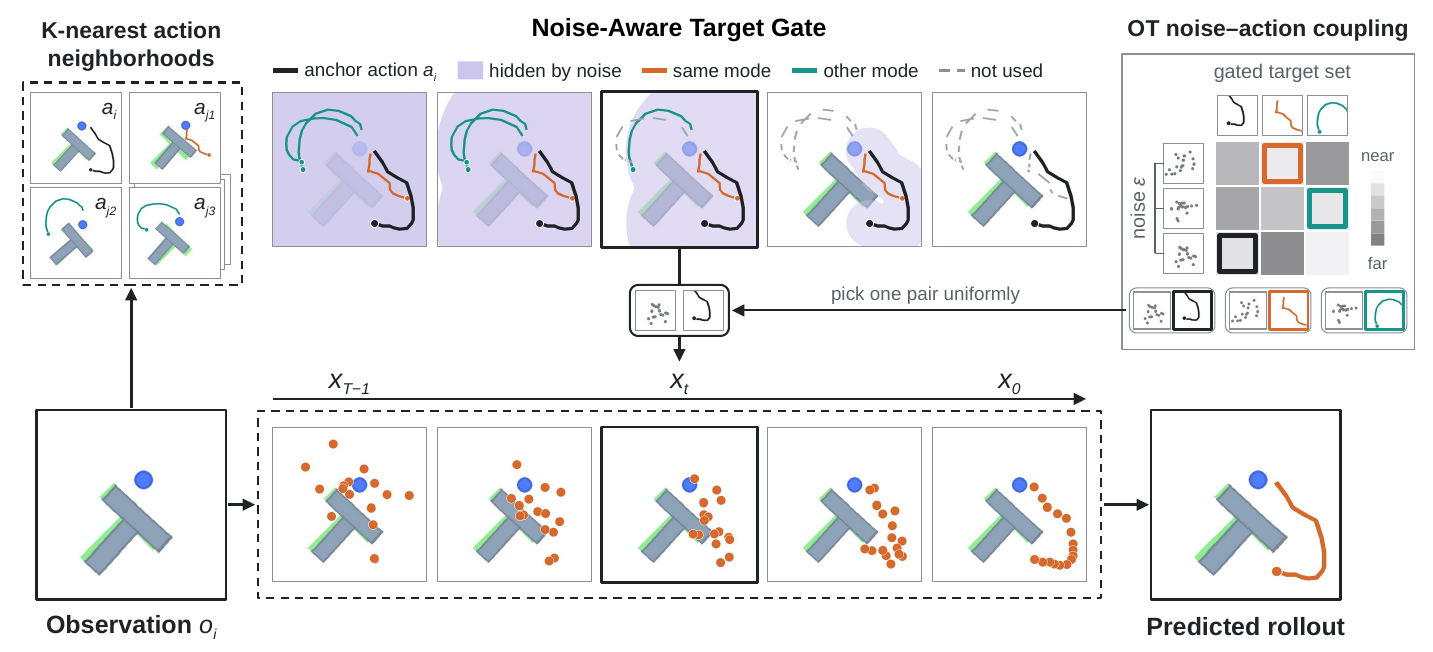}
    \caption{\textbf{Overview of our training pipeline.}
    Vicinal Diffusion Policy builds on Diffusion Policy by modifying target selection and noise assignment.
    For the anchor observation $o_i$, we retrieve action chunks from its $K$-sample neighborhood, including the anchor itself (\cref{sec:neighborhood}).
    At each noise level, a neighbor action stays in the gated target set only while the noise hides its difference from the anchor action $a_i$.
    Distant neighbors are therefore used only at high noise, and the final steps use $a_i$ alone (\cref{sec:windows}).
    The gated actions are matched to Gaussian noise samples by the Hungarian algorithm, and one matched pair drawn uniformly forms $x_t$ at the sampled step (\cref{sec:ot}).}
    \label{fig:pipeline}
\end{figure*}

\paragraph{Action memorization in generative policies}
Generative policies, such as diffusion- and flow-matching-based models, have been widely used to model multimodal action distributions in behavior cloning~\cite{chi2023diffusion, hu2024adaflow}.
However, their expressive capacity does not necessarily guarantee the preservation of behavioral diversity in demonstrations~\cite{pan2026much}.
Prior studies have shown that diffusion models can memorize individual training samples, particularly in data-scarce regimes~\cite{gu2025on}.
In robot manipulation, recent studies have shown that generative policies trained on limited demonstrations can exhibit retrieval-like behavior, producing actions that closely resemble those in train set~\cite{he2026demystifying}.
Standard demonstration datasets also provide insufficient coverage of alternative actions under similar observations~\cite{chia2026explicit}, and generative policies can favor a subset of valid action modes even when demonstrations are balanced~\cite{zhang2026immiscible}.

\vspace{-5.2pt}
\paragraph{Vicinal supervision and demonstration retrieval.}
Vicinal risk minimization extends supervision beyond observed samples by replacing each training example with a distribution over its vicinity~\cite{chapelle2000vicinal}.
Following a similar intuition, prior works in image generation~\cite{ding2021ccgan,ding2026ccdm} learn conditional distributions with samples from nearby labels, providing supervision for label values with few or no training samples.
In robot imitation learning, retrieval-based methods have leveraged existing demonstrations to guide action prediction or augment policy learning~\cite{pari2022surprising,du2023behavior}.
Beyond individual state-action pairs, relevant sub-trajectories can be retrieved to support policy learning from limited demonstrations~\cite{memmel2024strap}.
Recent approaches further exploit motion similarity for demonstration retrieval or incorporate differences between current observations and retrieved examples into action prediction~\cite{lin2025flowretrieval,pfeifer2026difference}.
In contrast, VDP uses retrieved actions as noise-gated alternative targets for same observation, without additional data.

\noindent\paragraph{Noise-aware diffusion training.}
Prior work has addressed differences across noise levels by training denoising experts specialized for different stages~\cite{balaji2022ediffi, feng2023ernie} or SNR-dependent loss weighting~\cite{choi2022perception, hang2023efficient}.
Ambient Diffusion Omni and Ambient Diffusion Policy use lower-quality data only at noise levels where it is admissible, including sample-specific ranges~\cite{daras2025ambient,wei2026ambient}.
Separately, optimal transport coupling has been used to construct simpler generative paths~\cite{tong2024improving}, while Immiscible Diffusion Policy demonstrates that action and noise pairing can affect the preservation of distinct action modes~\cite{zhang2026immiscible}. 
Motivated by these findings, VDP selects neighboring action targets according to their discrepancy from the anchor action relative to the diffusion noise level, and applies optimal transport matching over the selected targets. 
    
\section{Method}
\label{sec:method}

\subsection{Problem Formulation}
\label{sec:problem}

Let $\mathcal{D}=\{(o_i,a_i)\}_{i=1}^{N}$ be a demonstration dataset, where $o_i$ is an observation and $a_i$ is its associated action chunk, normalized per dimension to $[-1,1]$ using the action normalizer of Diffusion Policy.
Let $T$ denote the total number of diffusion timesteps, and let $\{\beta_s\}_{s=0}^{T-1}$ denote the noise schedule.
Diffusion Policy samples a training pair $(o_i,a_i)$ uniformly from $\mathcal{D}$, a timestep $t\sim\operatorname{Uniform}\{0,\ldots,T-1\}$, and noise $\epsilon\sim\mathcal{N}(0,I)$, and constructs
\begin{equation}
    x_t
    =
    \sqrt{\bar{\alpha}_t}a_i
    +
    \sqrt{1-\bar{\alpha}_t}\epsilon,
    \qquad
    \bar{\alpha}_t=\prod_{s=0}^{t}(1-\beta_s).
    \label{eq:forward}
\end{equation}
As $t$ increases, $\bar{\alpha}_t$ decreases, placing less weight on the clean action $a_i$ and more weight on the noise $\epsilon$ in $x_t$.
The denoiser $\epsilon_\theta$ is trained to minimize
\begin{equation}
    \mathcal{L}_{\mathrm{DP}}
    =
    \mathbb{E}_{i,t,\epsilon}
    \left[
        \left\|
        \epsilon-\epsilon_\theta(x_t,t,o_i)
        \right\|_2^2
    \right].
    \label{eq:dp_loss}
\end{equation}

Although Diffusion Policy can model a conditional distribution $p(a\mid o)$, each training pair provides only one demonstrated action $a_i$ for its corresponding observation $o_i$.
We therefore retrieve actions from demonstrations with similar observations as candidate targets and determine which candidates are used based on the diffusion noise level.

\subsection{K-Nearest Action Neighborhoods}
\label{sec:neighborhood}

\begin{figure}[t]
  \centering
  \includegraphics[width=\linewidth]{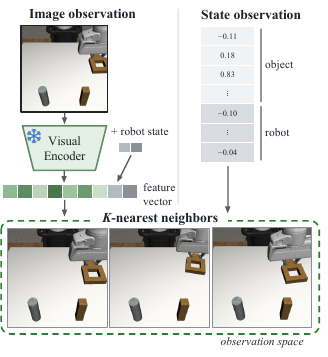}
 \caption{
Overview of observation-based K-nearest action neighborhoods.
Image observations are represented by visual encoder features together with the robot state, and state observations by the state itself, with all state values standardized.
Nearest neighbors are retrieved in this descriptor space, and their action chunks form the candidate target set.
}
  \label{fig:neighbors}
\end{figure}

To obtain candidate action targets, we retrieve demonstrations whose observations are similar to the anchor observation.
As illustrated in Fig.~\ref{fig:neighbors}, we construct a task-specific descriptor $\phi(o)$ from the most recent frame in each observation and perform nearest-neighbor search in the resulting descriptor space.
For state-based tasks, $\phi(o)$ is the standardized low-dimensional state observation.
For image-based tasks, $\phi(o)$ is built from the inputs that the policy itself receives.
We encode each camera image with a frozen pretrained visual encoder, compress the feature of each camera with PCA, and concatenate the compressed features with the standardized robot proprioception.

For each anchor sample $(o_i,a_i)$, we define $\mathcal{N}_i$ as the neighborhood containing the anchor and the $K-1$ other samples closest to it, as measured by the Euclidean distance $\|\phi(o_i)-\phi(o_j)\|_2$.
We denote their associated actions by $\mathcal{A}_i=\{a_j\mid j\in\mathcal{N}_i\}$, which form the candidate target set.
All neighborhoods are computed once before training.

\begin{figure*}[t]
    \centering
    \includegraphics[width=\textwidth]{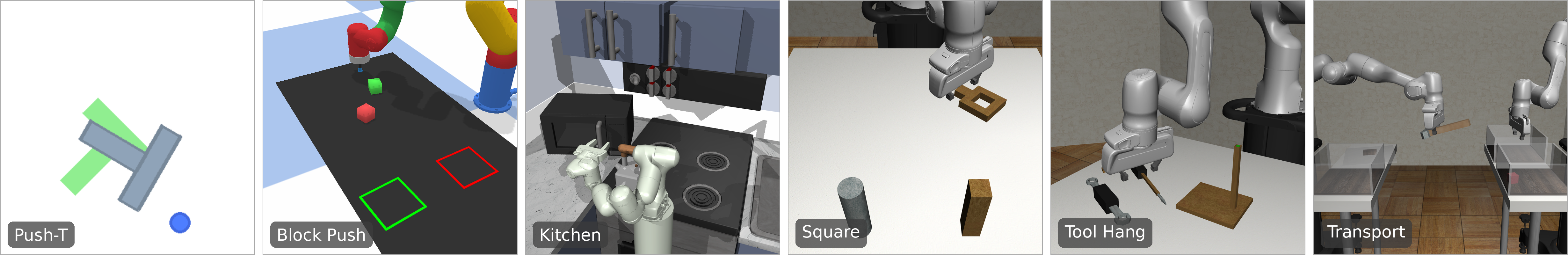}
    \caption{\textbf{Simulation tasks.}
    We evaluate on six simulated manipulation tasks. From left to right:
    Push-T~\cite{chi2023diffusion},
    Block Push~\cite{florence2022implicit}, and
    Kitchen~\cite{gupta2020relay},
    which exhibit high action multimodality, and
    Square, Tool Hang, and Transport from the
    Robomimic benchmark~\cite{mandlekar2022whatmatters},
    which exhibit low action multimodality.}
    \label{fig:tasks}
\end{figure*}

\subsection{Noise-aware Target Gate}
\label{sec:windows}
A robot policy must represent diverse action modes without sacrificing the trajectory precision required for successful execution.
We therefore use neighboring actions to provide alternative targets at early, high-noise denoising stages and progressively restrict the targets toward the observation-specific anchor action as the noise decreases.
We control this coarse-to-precise target selection using both the action discrepancy and the diffusion noise level.

To quantify the diffusion noise level, we use the signal-to-noise ratio (SNR), which has been used to characterize the timestep-dependent learning behavior of diffusion models~\cite{choi2022perception,hang2023efficient}.
In the forward process, the clean action and noise are scaled by $\sqrt{\bar{\alpha}_t}$ and $\sqrt{1-\bar{\alpha}_t}$, respectively.
Their squared scaling ratio is
\begin{equation}
    \mathrm{SNR}_t
    =
    \frac{\bar{\alpha}_t}{1-\bar{\alpha}_t}.
    \label{eq:snr}
\end{equation}
A high SNR corresponds to a low-noise timestep at which action-specific differences remain prominent, whereas a low SNR corresponds to a high-noise timestep at which these differences are less distinguishable.

For each candidate action $a_j\in\mathcal{A}_i$, we combine its discrepancy from the anchor action $a_i$ with the current SNR:
\begin{equation}
    s_{ij}(t)
    =
    \mathrm{SNR}_t
    \frac{\|a_j-a_i\|_2^2}{d},
    \label{eq:gate_score}
\end{equation}
where $d$ is the number of entries in an action chunk, given by the prediction horizon multiplied by the action dimension.
Under the same Gaussian noise sample, this score equals the mean squared distance between the two noised actions, normalized by the noise variance $1-\bar{\alpha}_t$.
Thus, the same action discrepancy receives a larger score at low noise and a smaller score at high noise.

We threshold this score by $c$ because observation similarity alone does not guarantee that the corresponding actions are compatible.
This filtering allows close neighbors to remain available across a broader range of noise levels while restricting distant neighbors to high-noise timesteps.
Since very close neighbors may still pass the threshold at low noise, we additionally use $\tau$ to reserve the final refinement steps exclusively for the anchor action.
The resulting gated target set is
\begin{equation}
    \mathcal{G}_i(t)
    =
    \begin{cases}
        \{a_i\}, & t<\tau,\\
        \{a_j\in\mathcal{A}_i:s_{ij}(t)\leq c\}, & t\geq\tau,
    \end{cases}
    \label{eq:gated_set}
\end{equation}
where $c>0$ is gate threshold and $\tau\in\{0,\ldots,T-1\}$ is the low-noise boundary.

\subsection{Optimal-Transport Noise--Action Coupling}
\label{sec:ot}

Given the gated target set $\mathcal{G}_i(t)$, a candidate action and a Gaussian noise sample could simply be drawn independently, as in Diffusion Policy. 
Instead, we pair the candidate actions with Gaussian noise samples through optimal transport, following prior coupling methods~\cite{tong2024improving}. 
This coupling reduces the displacement between each action and its paired noise while preserving both marginal distributions. 
We match only within $\mathcal{G}_i(t)$, so all coupled candidates share the same conditioning observation $o_i$.

Specifically, we sample one Gaussian noise vector for each candidate in $\mathcal{G}_i(t)$ and match the two sets one-to-one by minimizing the total Euclidean distance with the Hungarian algorithm.
We then draw one matched pair $(\tilde a,\tilde\epsilon)$ uniformly at random, so that every candidate is equally likely to serve as the target and $\tilde\epsilon$ remains distributed as $\mathcal{N}(0,I)$.
The assignment preserves the action and noise marginals while introducing dependence between them.
The selected pair defines the noised action
\begin{equation}
    \tilde x_t
    =
    \sqrt{\bar{\alpha}_t}\tilde a
    +
    \sqrt{1-\bar{\alpha}_t}\tilde\epsilon.
\end{equation}
The denoiser remains conditioned on the anchor observation $o_i$,
even when a neighboring action is selected as the target.
We train it using the noise-prediction loss under this coupling:
\begin{equation}
    \mathcal{L}
    =
    \mathbb{E}_{i,t,(\tilde a,\tilde\epsilon)}
    \left[
        \left\|
        \tilde\epsilon
        -
        \epsilon_\theta(\tilde x_t,t,o_i)
        \right\|_2^2
    \right].
    \label{eq:final_loss}
\end{equation}

Overall, VDP combines neighborhood-based action supervision, noise-aware target gating, and optimal-transport coupling without modifying the denoiser architecture or inference procedure.
\section{Experiment}

\begin{table*}[t]
\centering
\normalsize
\setlength{\tabcolsep}{3pt}
\renewcommand{\arraystretch}{1.25}
\setlength{\aboverulesep}{0pt}
\setlength{\belowrulesep}{0pt}
\definecolor{oursbg}{rgb}{0.93,0.93,0.93}
\newcommand{\pmS}[1]{{\scriptsize$\pm$#1}}
\begin{tabular*}{\textwidth}{
  @{\extracolsep{\fill}}
  llc>{\columncolor{oursbg}}c@{\hspace{12pt}}lc>{\columncolor{oursbg}}c
}
\toprule
& \multicolumn{3}{c}{Image Observations}
& \multicolumn{3}{c}{State Observations} \\
\cmidrule(lr){2-4}
\cmidrule(l){5-7}

Multimodality
& Task & DP & VDP (Ours)
& Task & DP & VDP (Ours) \\
\midrule

High
& Push-T
& 0.428\pmS{0.058}
& \textbf{0.435}\pmS{0.040}
& Block Push
& 0.243\pmS{0.020}
& \textbf{0.315}\pmS{0.045} \\

& & &
& Kitchen
& 1.827\pmS{0.196}
& \textbf{1.967}\pmS{0.070} \\

\midrule

Low
& Square
& 0.928\pmS{0.013}
& \textbf{0.937}\pmS{0.016}
& Square
& 0.920\pmS{0.015}
& \textbf{0.923}\pmS{0.020} \\

& Tool Hang
& 0.807\pmS{0.038}
& \textbf{0.858}\pmS{0.016}
& Tool Hang
& 0.660\pmS{0.048}
& \textbf{0.680}\pmS{0.017} \\

& Transport
& \textbf{0.860}\pmS{0.040}
& \textbf{0.860}\pmS{0.104}
& Transport
& 0.813\pmS{0.040}
& \textbf{0.847}\pmS{0.016} \\

\bottomrule
\end{tabular*}

\caption{
\textbf{Task Performance Results.}
Vicinal Diffusion Policy (VDP) matches or exceeds the mean task performance of Diffusion Policy (DP) in all settings.
Kitchen reports the number of completed subtasks out of 4, and the other tasks report scores between 0 and 1.
Bold marks the better method, and results are mean $\pm$ std over three seeds.
Metrics are defined in Sec.~\ref{sec:performance}.
}
\label{tab:task_performance}
\end{table*}

\begin{table*}[t]
\centering
\small
\setlength{\tabcolsep}{3pt}
\renewcommand{\arraystretch}{1.25}
\definecolor{oursbg}{rgb}{0.93,0.93,0.93}
\newcommand{\pmS}[1]{{\scriptsize$\pm$#1}}
\begin{NiceTabular*}{\textwidth}{@{\extracolsep{\fill}}ll cccc ccc@{}}
\CodeBefore
  \rowcolor{oursbg}{5,7,9}
\Body
\toprule
& & \multicolumn{4}{c}{Multimodal states} & \multicolumn{3}{c}{Held-out states} \\
\cmidrule(lr){3-6} \cmidrule(l){7-9}
Task & Method
& $\bar H$ & Multi-mode & Minority & Vendi
& Recall & Precision & Vendi \\
& & & {\scriptsize (states)} & {\scriptsize ($\le$0.5)} & & & & \\
\midrule
Push-T
& Diffusion Policy
& 0.03\pmS{0.03} & 0.3\pmS{0.6} & 0.01\pmS{0.01} & 1.29\pmS{0.08}
& 0.00\pmS{0.00} & 0.69\pmS{0.01} & 1.17\pmS{0.02} \\
& VDP (Ours)
& \textbf{0.33}\pmS{0.05} & \textbf{3.7}\pmS{0.6} & \textbf{0.11}\pmS{0.02} & \textbf{2.86}\pmS{0.15}
& \textbf{0.11}\pmS{0.02} & \textbf{0.71}\pmS{0.04} & \textbf{2.09}\pmS{0.03} \\
\addlinespace[3pt]
Block Push
& Diffusion Policy
& 0.12\pmS{0.01} & 11.0\pmS{2.6} & 0.06\pmS{0.01} & 1.21\pmS{0.04}
& 0.01\pmS{0.00} & 0.88\pmS{0.01} & 1.03\pmS{0.00} \\
& VDP (Ours)
& \textbf{0.34}\pmS{0.01} & \textbf{32.0}\pmS{2.0} & \textbf{0.18}\pmS{0.01} & \textbf{1.60}\pmS{0.02}
& \textbf{0.02}\pmS{0.00} & 0.88\pmS{0.01} & \textbf{1.11}\pmS{0.01} \\
\addlinespace[3pt]
Kitchen
& Diffusion Policy
& 0.35\pmS{0.02} & 15.3\pmS{1.2} & 0.14\pmS{0.00} & 6.17\pmS{0.04}
& 0.03\pmS{0.01} & \textbf{0.98}\pmS{0.00} & 2.10\pmS{0.04} \\
& VDP (Ours)
& \textbf{0.73}\pmS{0.00} & \textbf{31.0}\pmS{0.0} & \textbf{0.29}\pmS{0.00} & \textbf{24.40}\pmS{1.11}
& \textbf{0.14}\pmS{0.01} & 0.97\pmS{0.00} & \textbf{4.01}\pmS{0.11} \\
\bottomrule
\end{NiceTabular*}
\caption{
\textbf{Behavioral Diversity Results.}
VDP recovers demonstrated modes that Diffusion Policy collapses on all three tasks, while precision on held-out states stays nearly unchanged.
For reference, the demonstrations reach $\bar H$ of 1 on Push-T and Block Push and 0.80 on Kitchen.
Bold marks the better method, and results are mean $\pm$ std over three seeds.
Metrics are defined in Sec.~\ref{sec:diversity}.
}
\label{tab:diversity}
\end{table*}

\subsection{Experimental Setup}
\label{sec:setup}

\paragraph{Environments and Datasets.}
We evaluate on six simulated manipulation tasks (\cref{fig:tasks}), grouped by the multimodality of their demonstrations.
\emph{High-multimodality} tasks admit multiple valid modes from similar states.
In \textbf{Push-T}~\cite{florence2022implicit}, T-shaped block can be pushed from either side.
In \textbf{Block Push}~\cite{shafiullah2022bet}, demonstrations exhibit four modes corresponding to the choice of the first block and its target.
In \textbf{Kitchen}~\cite{gupta2020relay}, four target subtasks can be completed in different orders.
\emph{Low-multimodality} tasks emphasize precise execution and include \textbf{Square}, \textbf{Tool Hang}, and \textbf{Transport} from Robomimic~\cite{mandlekar2022whatmatters}.
We evaluate Push-T with image observations, Block Push and Kitchen with state observations, and Robomimic tasks with both.
Further environment, dataset, and action-space details are provided in the supplementary material.

\paragraph{Baseline.}
We compare against vanilla Diffusion Policy with the CNN-based (U-Net) denoiser, using the official configuration of each task.
Because VDP changes only the training targets and noise assignment, both methods share the architecture, noise schedule, sampler, and all training hyperparameters.

\paragraph{Implementation details.}
We use $K=8$ samples per neighborhood, set the low-noise boundary to $\tau=10$ out of $T=100$ diffusion steps, and set the gate threshold to $c=0.5$, except for Kitchen, where we use $c=0.1$, and Square with image observations, where we use $\tau=30$ and $c=0.05$.
For image-based tasks, the visual encoder of the descriptor is frozen ResNet-18 pretrained on ImageNet.
Each model is trained for 500 epochs with three seeds, and we evaluate the final checkpoint.

\subsection{Task Performance}
\label{sec:performance}

\paragraph{Metrics.}
Push-T reports the success rate, the fraction of episodes in which the target area coverage reaches 0.95.
On Block Push, we report the average of $p_1$ and $p_2$, where $p_n$ is the fraction of episodes with at least $n$ of the two blocks in their targets.
On Kitchen, we report Avg.\ Tasks, the expected number of completed subtasks out of 4~\cite{lee2024vqbet}.
Robomimic tasks also report the success rate.

\paragraph{Results.}
\Cref{tab:task_performance} shows that the diversity VDP adds does not cost task performance.
On the high-multimodality tasks, VDP achieves comparable performance on Push-T and higher mean performance on Block Push and Kitchen.
These are also the tasks on which VDP recovers the demonstrated modes (\cref{tab:diversity}), so the policy reproduces more strategies while executing them at least as well.
On the low-multimodality tasks, VDP matches or improves on Diffusion Policy in all settings.
In these tasks most retrieved neighbors come from nearly identical situations, and the steps below $\tau$ are always trained on the sample's own action, so borrowing neighbor actions does not degrade precise execution.

\begin{figure*}[!t]
\centering
\includegraphics[width=\linewidth]{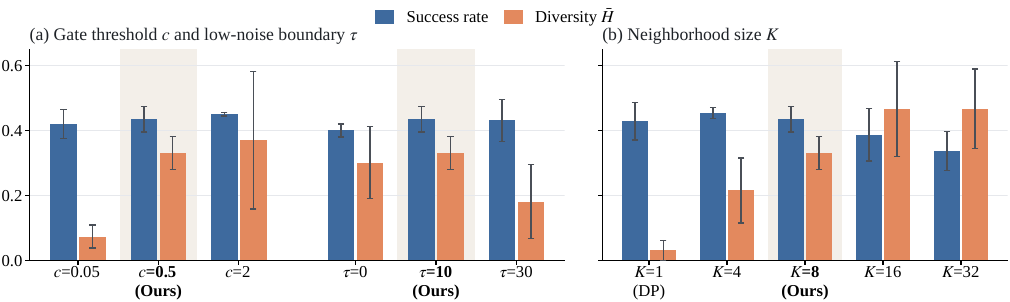}
\caption{\textbf{Hyperparameters sensitivity on Push-T.}
Bars show mean success rate and normalized mode entropy $\bar H$ over three seeds, with error bars indicating standard deviations.
Each group varies one parameter while keeping the others at their defaults: $c=0.5$, $\tau=10$, and $K=8$.
Neighborhood size $K$ includes the anchor, so $K=1$ reduces to Diffusion Policy.
}
\label{fig:hyperparameter}
\end{figure*}

\subsection{Behavioral Diversity}
\label{sec:diversity}
Since a policy that always executes the same strategy can still succeed, success rate alone cannot reveal mode collapse.
We therefore measure diversity of behaviors, asking whether the policy reproduces the distinct strategies present in the demonstrations.

\paragraph{Evaluation setting.}
We evaluate each policy at two kinds of states.
\emph{Multimodal states} are states at which several strategies are equally valid.
At each one, we sample a batch of action chunks and label each chunk by the strategy it commits to.
On \textbf{Push-T}, we construct 12 symmetric states at which pushing the T from the left or from the right is equally valid, and label each chunk by the side it pushes.
On \textbf{Block Push}, the demonstrations choose the first block and its target uniformly at every initial state, so we use 50 test initial states and label each chunk by the block and target it heads to first.
On \textbf{Kitchen}, all demonstrations start from nearly the same state but begin with one of three subtasks, so we use the initial states of 32 training demonstrations and label each chunk by the subtask it heads to first.
\emph{Held-out states} are drawn from the held-out demonstrations and test 
whether the diversity extends to states the policy was not trained on.
At each held-out state, we compare the policy's chunks with the demonstrated chunks at the nearest training states.

\paragraph{Metrics.}
At multimodal states, $\bar H$ is the entropy of the mode distribution normalized to lie between 0 and 1, where 0 means that all samples share one mode and 1 means that all modes are equally frequent~\cite{pielou1966measurement}.
Multi-mode counts the states at which at least two modes each receive at least 10\% of the samples.
Minority is the share of the second most frequent choice of the pushing side on Push-T, the first block on Block Push, and the first subtask on Kitchen.
We average $\bar H$ and Minority over the multimodal states.
At the held-out states, recall is the fraction of demonstrated chunks that the policy's chunks cover, and precision is the fraction of the policy's chunks that lie within the support of the demonstrated chunks, both estimated with $k$-nearest neighbors~\cite{kynkaanniemi2019improved}.
At both kinds of states, we also report the Vendi score~\cite{friedman2023vendi}, the effective number of distinct chunks among the samples.
\vspace{-5pt}

\paragraph{Results.}
\Cref{tab:diversity} shows that VDP recovers the demonstrated modes that Diffusion Policy collapses on all three tasks.
On Push-T, Diffusion Policy pushes from the same side at almost every symmetric state, while VDP uses both sides at about a third of them.
On Block Push and Kitchen, VDP at least doubles both the mode entropy and the number of multi-mode states, with Kitchen entropy approaching that of the demonstrations.
At held-out states, VDP raises recall on Push-T and Kitchen, so the diversity extends to states it was not trained on, while recall on Block Push stays low for both methods.
Precision remains nearly unchanged across tasks, while task performance is maintained or improved (\cref{tab:task_performance}), indicating broader behavioral coverage without sacrificing precision.

\begin{figure*}[!t]
  \centering
  \includegraphics[width=0.8\textwidth]{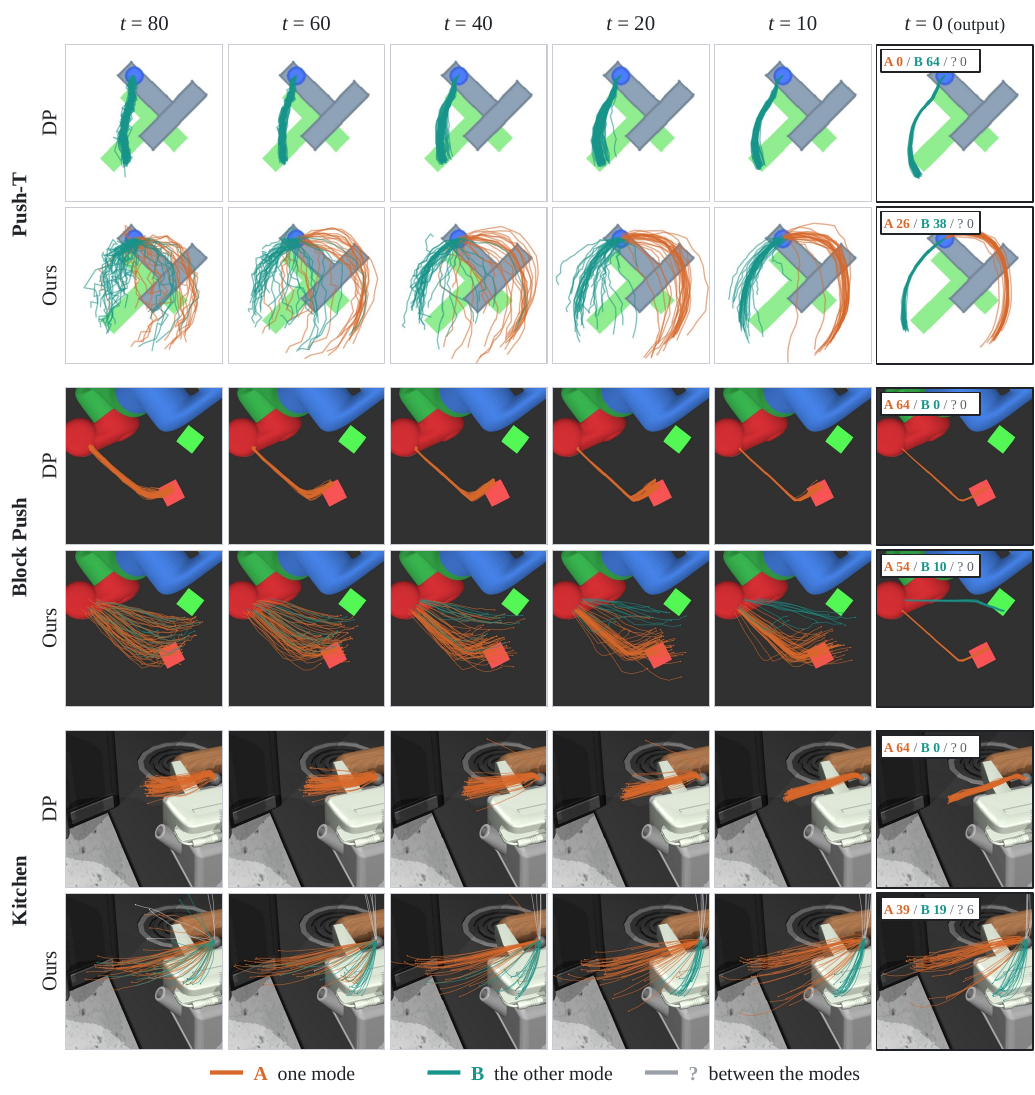}
  \caption{\textbf{Qualitative comparison of denoising action chunks.}
Predicted chunks $\hat{x}_0$ of 64 samples at each reverse step $t$, colored by the mode of their final output ($t=0$); boxes count the final outputs per mode.
Diffusion Policy commits to one mode from $t=80$, while VDP splits into both modes as noise is removed.}
  \vspace{-5pt}
  \label{fig:qualitative}
\end{figure*}

\begin{table}[t]
\centering
\setlength{\tabcolsep}{2pt}
\renewcommand{\arraystretch}{1.1}
\definecolor{oursbg}{rgb}{0.93, 0.93, 0.93}
\begin{NiceTabular*}{\linewidth}{@{\extracolsep{\fill}}l cc cc cc@{}}
\CodeBefore
  \rowcolor{oursbg}{4}
\Body
\toprule
 & \multicolumn{2}{c}{Push-T} & \multicolumn{2}{c}{Block Push} & \multicolumn{2}{c}{Kitchen} \\
\cmidrule(lr){2-3}\cmidrule(lr){4-5}\cmidrule(l){6-7}
Variant & Succ.$\uparrow$ & $\bar H$ & Score$\uparrow$ & $\bar H$ & Tasks$\uparrow$ & $\bar H$ \\
\midrule
Diffusion Policy & 0.43 & 0.03 & 0.24 & 0.12 & 1.83 & 0.35 \\
\midrule
\textbf{VDP (Ours)}   & 0.44 & 0.33 & 0.32 & 0.34 & 1.97 & 0.73 \\
\quad w/o gate        & 0.26 & 0.45 & 0.18 & 0.50 & 0.49 & 0.67 \\
\quad w/o OT          & 0.42 & 0.42 & 0.31 & 0.38 & 1.81 & 0.74 \\
\quad fixed window    & 0.48 & 0.25 & 0.27 & 0.32 & 1.45 & 0.70 \\
\bottomrule
\end{NiceTabular*}
\caption{Ablation results averaged over three seeds.
Metrics follow those defined in \cref{sec:performance,sec:diversity}.
\emph{w/o gate} uses neighboring actions as targets at all diffusion timesteps.
\emph{w/o OT} pairs the selected targets with independent Gaussian noise instead of OT matching.
\emph{fixed window} uses all neighboring actions as targets at $t \ge 20$ and only the anchor action at $t < 20$.
}
\label{tab:ablation}
\end{table}

\subsection{Ablation Study and Analysis} 
\label{sec:ablation}

\Cref{tab:ablation} compares VDP with variants that remove or replace individual components.
Removing the gate allows neighboring actions to serve as targets at all noise levels, including the final refinement steps.
This reduces task performance on all three tasks, most sharply on Kitchen, while increasing diversity only on Push-T and Block Push.
Replacing the gate with a fixed window at $t \ge 20$ keeps performance on Push-T but lowers it on Block Push and Kitchen, and diversity is lower than VDP on all three tasks.
Removing OT coupling slightly increases entropy but lowers task performance on all three tasks, most clearly on Kitchen.

\paragraph{Hyperparameter sensitivity.}
\Cref{fig:hyperparameter} shows sensitivity of each parameter on Push-T.
Success stays within the seed variation for all $c$ and $\tau$, so they mainly control diversity.
A small $c$ or a large $\tau$ removes most neighbor targets, and the policy falls back to one behavior.
A large $c$ makes $\bar H$ vary widely across seeds, from 0.13 to 0.53.
Diversity saturates at $K=16$, and larger $K$ lowers success to 0.34 at $K=32$.
The defaults $c=0.5$, $\tau=10$, and $K=8$ give high success with stable diversity.

\subsection{Qualitative Results}
\label{sec:qualitative}
\Cref{fig:qualitative} shows how the action chunks of each policy form during denoising at one observation from the demonstrations of each task.
At each step, we draw the clean chunk predicted for 64 samples, colored by their final modes.
On all three tasks, DP predicts nearly the same chunk for all 64 samples already at high noise, and every final output falls into one mode.
VDP instead predicts widely spread chunks at high noise, and these chunks do not yet reveal the mode each sample will reach.
As the noise decreases, the samples form distinct groups, and their final modes become apparent at intermediate noise levels.
At lower noise levels, VDP further refines each chunk while preserving its selected mode.
\section{Conclusion}

We introduced VDP, a training-time approach that leverages neighboring demonstration actions while adapting their use as supervision targets to the diffusion noise level.
By adapting noise-aware target gate and incorporating optimal transport matching, VDP enables broader action supervision at high noise levels while preserving precise action reconstruction at low noise levels.
VDP recovers alternative demonstrated behaviors that Diffusion Policy often misses, while improving task performance.
Experiments across robotic manipulation tasks demonstrate the effectiveness of this approach, highlighting the importance of VDP for learning from multimodal demonstrations.

\section*{LLM Usage Statement}
The authors used ChatGPT and Claude solely to improve the grammar, wording, and clarity of author-written text in the manuscript.
All LLM-assisted revisions were reviewed and approved by the authors.

{
    \small
    \bibliographystyle{ieeenat_fullname}
    \bibliography{main}

@String(CVPR= {IEEE Conf. Comput. Vis. Pattern Recog.})

@String(ICLR = {Int. Conf. Learn. Represent.})

@String(CVPR  = {CVPR})

@String(ICLR  = {ICLR})

@article{zare2024survey,
  title={A survey of imitation learning: Algorithms, recent developments, and challenges},
  author={Zare, Maryam and Kebria, Parham M and Khosravi, Abbas and Nahavandi, Saeid},
  journal={IEEE Transactions on Cybernetics},
  volume={54},
  number={12},
  pages={7173--7186},
  year={2024},
  publisher={IEEE}
}

@InProceedings{mandlekar2022whatmatters,
  title = 	 {What Matters in Learning from Offline Human Demonstrations for Robot Manipulation},
  author =       {Mandlekar, Ajay and Xu, Danfei and Wong, Josiah and Nasiriany, Soroush and Wang, Chen and Kulkarni, Rohun and Fei-Fei, Li and Savarese, Silvio and Zhu, Yuke and Mart\'in-Mart\'in, Roberto},
  booktitle = 	 {Proceedings of the 5th Conference on Robot Learning},
  pages = 	 {1678--1690},
  year = 	 {2022},
  editor = 	 {Faust, Aleksandra and Hsu, David and Neumann, Gerhard},
  volume = 	 {164},
  series = 	 {Proceedings of Machine Learning Research},
  month = 	 {08--11 Nov},
  publisher =    {PMLR},
}

@INPROCEEDINGS{zhao2023learning, 
    AUTHOR    = {Tony Z. Zhao AND Vikash Kumar AND Sergey Levine AND Chelsea Finn}, 
    TITLE     = {{Learning Fine-Grained Bimanual Manipulation with Low-Cost Hardware}}, 
    BOOKTITLE = {Proceedings of Robotics: Science and Systems}, 
    YEAR      = {2023}, 
    ADDRESS   = {Daegu, Republic of Korea}, 
    DOI       = {10.15607/RSS.2023.XIX.016} 
}

@inproceedings{shafiullah2022bet,
  title     = {Behavior Transformers: Cloning $k$ Modes with One Stone},
  author    = {Shafiullah, Nur Muhammad Mahi and Cui, Zichen and
               Altanzaya, Ariuntuya and Pinto, Lerrel},
  booktitle = {Advances in Neural Information Processing Systems (NeurIPS)},
  year      = {2022},
  volume    = {35}
}

@inproceedings{chi2023diffusion,
  title     = {Diffusion Policy: Visuomotor Policy Learning via Action Diffusion},
  author    = {Chi, Cheng and Feng, Siyuan and Du, Yilun and Xu, Zhenjia and
               Cousineau, Eric and Burchfiel, Benjamin C. M. and Song, Shuran},
  booktitle = {Proceedings of Robotics: Science and Systems (RSS)},
  year      = {2023},
  doi       = {10.15607/RSS.2023.XIX.026}
}

@inproceedings{florence2022implicit,
  title={Implicit behavioral cloning},
  author={Florence, Pete and Lynch, Corey and Zeng, Andy and Ramirez, Oscar A and Wahid, Ayzaan and Downs, Laura and Wong, Adrian and Lee, Johnny and Mordatch, Igor and Tompson, Jonathan},
  booktitle={Conference on robot learning},
  pages={158--168},
  year={2022},
  organization={PMLR}
}

@inproceedings{lee2024vqbet,
  title     = {Behavior Generation with Latent Actions},
  author    = {Lee, Seungjae and Wang, Yibin and Etukuru, Haritheja and Kim, H. Jin and Shafiullah, Nur Muhammad Mahi and Pinto, Lerrel},
  booktitle = {Proceedings of the 41st International Conference on Machine Learning},
  pages     = {26991--27008},
  volume    = {235},
  year      = {2024},
  publisher = {PMLR},
  url       = {https://proceedings.mlr.press/v235/lee24y.html}
}

@inproceedings{reuss2023goal,
  title     = {Goal-Conditioned Imitation Learning using Score-based Diffusion Policies},
  author    = {Reuss, Moritz and Li, Maximilian and Jia, Xiaogang
               and Lioutikov, Rudolf},
  booktitle = {Robotics: Science and Systems},
  year      = {2023}
}

@inproceedings{ze2024dp3,
  title     = {{3D} Diffusion Policy: Generalizable Visuomotor Policy Learning
               via Simple {3D} Representations},
  author    = {Ze, Yanjie and Zhang, Gu and Zhang, Kangning and Hu, Chenyuan
               and Wang, Muhan and Xu, Huazhe},
  booktitle = {Robotics: Science and Systems},
  year      = {2024}
}

@inproceedings{ma2024hdp,
  title     = {Hierarchical Diffusion Policy for Kinematics-Aware
               Multi-Task Robotic Manipulation},
  author    = {Ma, Xiao and Patidar, Sumit and Haughton, Iain and James, Stephen},
  booktitle = {Proceedings of the IEEE/CVF Conference on Computer Vision
               and Pattern Recognition},
  pages     = {18081--18090},
  year      = {2024}
}

@inproceedings{hou2025dita,
  title     = {Dita: Scaling Diffusion Transformer for Generalist
               Vision-Language-Action Policy},
  author    = {Hou, Zhi and Zhang, Tianyi and Xiong, Yuwen and Duan, Haonan
               and Pu, Hengjun and Tong, Ronglei and Zhao, Chengyang
               and Zhu, Xizhou and Qiao, Yu and Dai, Jifeng and Chen, Yuntao},
  booktitle = {Proceedings of the IEEE/CVF International Conference
               on Computer Vision},
  pages     = {7686--7697},
  year      = {2025}
}

@inproceedings{pan2026much,
 author = {Pan, Chaoyi and Anantharaman, Giridharan and Huang, Nai-Chieh and Jin, Claire and Pfrommer, Daniel and Yuan, Chenyang and Permenter, Frank and Qu, Guannan and Boffi, Nicholas and Shi, Guanya and Simchowitz, Max},
 booktitle = {International Conference on Learning Representations},
 editor = {C. Vondrick and B. Hariharan and C. Raffel and L. Pinto and D. Yang and A. Faust},
 pages = {90575--90614},
 title = {Much Ado About Noising: Dispelling the Myths of Generative Robotic Control},
 url = {https://proceedings.iclr.cc/paper_files/paper/2026/file/9299ca9ed58731945e934adb5b71728c-Paper-Conference.pdf},
 volume = {2026},
 year = {2026}
}

@inproceedings{he2026demystifying,
  title={Demystifying robot diffusion policies: Action memorization and a simple lookup table alternative},
  author={He, Chengyang and Liu, Xu and Camps, Gadiel Mark Sznaier and Bruno, Joseph and Sartoretti, Guillaume Adrien and Schwager, Mac},
  booktitle={The Fourteenth International Conference on Learning Representations},
  year={2026}
}

@inproceedings{chia2026explicit,
  title     = {Explicitly capturing demonstrator multi-modality for distillation into diffusion policies},
  author    = {Chew Chia, Shao Yuan and Jiang, Rebecca H. and Agarwal, Abhinav and Hofmann, Andreas and Kaelbling, Leslie Pack and Tedrake, Russ},
  booktitle = {CoRL Workshop on Pretrain to Adapt},
  year      = {2026},
  note      = {arXiv:2611.10949}
}

@inproceedings{mandlekar2023mimicgen,
  title={{MimicGen}: A Data Generation System for Scalable Robot Learning using Human Demonstrations},
  author={Mandlekar, Ajay and Nasiriany, Soroush and Wen, Bowen and Akinola, Iretiayo and Narang, Yashraj and Fan, Linxi and Zhu, Yuke and Fox, Dieter},
  booktitle={7th Annual Conference on Robot Learning},
  year={2023}
}

@INPROCEEDINGS{pari2022surprising, 
    AUTHOR    = {Jyothish Pari AND {Nur Muhammad (Mahi)} Shafiullah AND {Sridhar Pandian} Arunachalam AND Lerrel Pinto}, 
    TITLE     = {{The Surprising Effectiveness of Representation Learning for Visual Imitation}}, 
    BOOKTITLE = {Proceedings of Robotics: Science and Systems}, 
    YEAR      = {2022}, 
    ADDRESS   = {New York City, NY, USA}, 
    MONTH     = {June}, 
    DOI       = {10.15607/RSS.2022.XVIII.010} 
}

@inproceedings{pfeifer2026difference,
  title={Difference-aware retrieval policies for imitation learning},
  author={Pfeifer, Quinn and Pronovost, Ethan and Shah, Paarth and Khetarpal, Khimya and Srinivasa, Siddhartha and Gupta, Abhishek},
  booktitle={International Conference on Learning Representations},
  volume={2026},
  pages={87175--87198},
  year={2026}
}

@inproceedings{hu2024adaflow,
  title     = {{AdaFlow}: Imitation Learning with
               Variance-Adaptive Flow-Based Policies},
  author    = {Hu, Xixi and Liu, Bo and Liu, Xingchao and Liu, Qiang},
  booktitle = {Advances in Neural Information Processing Systems},
  volume    = {37},
  year      = {2024},
  doi       = {10.52202/079017-4405},
  url       = {https://proceedings.neurips.cc/paper_files/paper/2024/hash/fa9cfdb49f7de3dee54007f84c0745b1-Abstract-Conference.html}
}

@inproceedings{ho2020denoising,
  title     = {Denoising Diffusion Probabilistic Models},
  author    = {Ho, Jonathan and Jain, Ajay and Abbeel, Pieter},
  booktitle = {Advances in Neural Information Processing Systems (NeurIPS)},
  year      = {2020}
}

@article{tong2024improving,
  title   = {Improving and Generalizing Flow-Based Generative Models with Minibatch Optimal Transport},
  author  = {Tong, Alexander and Fatras, Kilian and Malkin, Nikolay and Huguet, Guillaume and Zhang, Yanlei and Rector-Brooks, Jarrid and Wolf, Guy and Bengio, Yoshua},
  journal = {Transactions on Machine Learning Research (TMLR)},
  year    = {2024}
}

@inproceedings{gupta2020relay,
  title     = {Relay Policy Learning: Solving Long-Horizon Tasks via Imitation and Reinforcement Learning},
  author    = {Gupta, Abhishek and Kumar, Vikash and Lynch, Corey and Levine, Sergey and Hausman, Karol},
  booktitle = {Proceedings of the Conference on Robot Learning},
  pages     = {1025--1037},
  volume    = {100},
  year      = {2020},
  publisher = {PMLR},
  url       = {https://proceedings.mlr.press/v100/gupta20a.html}
}

@inproceedings{chapelle2000vicinal,
  title     = {Vicinal Risk Minimization},
  author    = {Chapelle, Olivier and Weston, Jason and Bottou, L{\'e}on and
               Vapnik, Vladimir},
  booktitle = {Advances in Neural Information Processing Systems (NeurIPS)},
  year      = {2000},
  volume    = {13}
}

@article{balaji2022ediffi,
  title         = {{eDiff-I}: Text-to-Image Diffusion Models with an
                   Ensemble of Expert Denoisers},
  author        = {Balaji, Yogesh and Nah, Seungjun and Huang, Xun and
                   Vahdat, Arash and Song, Jiaming and Zhang, Qinsheng and
                   Kreis, Karsten and Aittala, Miika and Aila, Timo and
                   Laine, Samuli and Catanzaro, Bryan and Karras, Tero and
                   Liu, Ming-Yu},
  journal       = {arXiv preprint arXiv:2211.01324},
  year          = {2022}
}

@inproceedings{feng2023ernie,
  title     = {{ERNIE-ViLG} 2.0: Improving Text-to-Image Diffusion Model
               with Knowledge-Enhanced Mixture-of-Denoising-Experts},
  author    = {Feng, Zhida and Zhang, Zhenyu and Yu, Xintong and Fang, Yewei and
               Li, Lanxin and Chen, Xuyi and Lu, Yuxiang and Liu, Jiaxiang and
               Yin, Weichong and Feng, Shikun and Sun, Yu and Chen, Li and
               Tian, Hao and Wu, Hua and Wang, Haifeng},
  booktitle = {Proceedings of the IEEE/CVF Conference on Computer Vision
               and Pattern Recognition (CVPR)},
  year      = {2023},
  pages     = {10135--10145}
}

@article{zhang2026immiscible,
  title         = {Immiscible Diffusion Policy: Preserving Multimodal Robot
                   Actions through Label-Free Noise Assignment},
  author        = {Zhang, Xiao and Chen, Yuxin and Liang, Zhixuan and
                   Zhan, Guojian and Li, Chenran and Xu, Chenfeng and
                   Tomizuka, Masayoshi and Li, Yiheng},
  journal       = {arXiv preprint arXiv:2610.09369},
  year          = {2026}
}

@inproceedings{choi2022perception,
  title={Perception Prioritized Training of Diffusion Models},
  author={Choi, Jooyoung and Lee, Jungbeom and Shin, Chaehun and Kim, Sungwon and Kim, Hyunwoo J. and Yoon, Sungroh},
  booktitle={Proceedings of the IEEE/CVF Conference on Computer Vision and Pattern Recognition},
  pages={11472--11481},
  year={2022}
}

@article{biroli2024dynamical,
  title={Dynamical Regimes of Diffusion Models},
  author={Biroli, Giulio and Bonnaire, Tony and de Bortoli, Valentin and M{\'e}zard, Marc},
  journal={Nature Communications},
  volume={15},
  pages={9957},
  year={2024},
  doi={10.1038/s41467-024-54281-3}
}

@article{wei2026ambient,
  title={Ambient Diffusion Policy: Imitation Learning from Suboptimal Data in Robotics},
  author={Wei, Adam and Pfaff, Nicholas and Cohn, Thomas and Day{\i}, Arif Kerem and Daskalakis, Constantinos and Daras, Giannis and Tedrake, Russ},
  journal={arXiv preprint arXiv:2606.12365},
  year={2026}
}

@article{gu2025on,
    title={On Memorization in Diffusion Models},
    author={Xiangming Gu and Chao Du and Tianyu Pang and Chongxuan Li and Min Lin and Ye Wang},
    journal={Transactions on Machine Learning Research},
    issn={2835-8856},
    year={2025},
    url={https://openreview.net/forum?id=D3DBqvSDbj},
    note={}
}

@inproceedings{hang2023efficient,
  title     = {Efficient Diffusion Training via {Min-SNR} Weighting Strategy},
  author    = {Hang, Tiankai and Gu, Shuyang and Li, Chen
               and Bao, Jianmin and Chen, Dong and Hu, Han
               and Geng, Xin and Guo, Baining},
  booktitle = {Proceedings of the IEEE/CVF International Conference on Computer Vision},
  pages     = {7441--7451},
  year      = {2023}
}

@article{friedman2023vendi,
  title   = {The {Vendi Score}: A Diversity Evaluation Metric for Machine Learning},
  author  = {Friedman, Dan and Dieng, Adji Bousso},
  journal = {Transactions on Machine Learning Research},
  year    = {2023},
  url     = {https://openreview.net/forum?id=g97OHbQyk1}
}

@inproceedings{kynkaanniemi2019improved,
  title     = {Improved Precision and Recall Metric for Assessing Generative Models},
  author    = {Kynk{\"a}{\"a}nniemi, Tuomas and Karras, Tero
               and Laine, Samuli and Lehtinen, Jaakko and Aila, Timo},
  booktitle = {Advances in Neural Information Processing Systems},
  volume    = {32},
  year      = {2019}
}

@inproceedings{ding2021ccgan,
    title={{CcGAN}: Continuous Conditional Generative Adversarial Networks for Image Generation},
    author={Xin Ding and Yongwei Wang and Zuheng Xu and William J Welch and Z. Jane Wang},
    booktitle={International Conference on Learning Representations},
    year={2021},
    url={https://openreview.net/forum?id=PrzjugOsDeE}
}

@article{ding2026ccdm,
  title={{CCDM}: Continuous conditional diffusion models for image generation},
  author={Ding, Xin and Wang, Yongwei and Zhang, Kao and Wang, Z Jane},
  journal={IEEE Transactions on Multimedia},
  year={2026},
  publisher={IEEE}
}

@inproceedings{du2023behavior,
  title     = {Behavior Retrieval: Few-Shot Imitation Learning by Querying Unlabeled Datasets},
  author    = {Du, Maximilian and Nair, Suraj and Sadigh, Dorsa and Finn, Chelsea},
  booktitle = {Proceedings of Robotics: Science and Systems},
  year      = {2023},
  doi       = {10.15607/RSS.2023.XIX.011},
  url       = {https://www.roboticsproceedings.org/rss19/p011.html}
}

@inproceedings{memmel2024strap,
  title     = {{STRAP}: Robot Sub-Trajectory Retrieval for Augmented Policy Learning},
  author    = {Memmel, Marius and Berg, Jacob and Chen, Bingqing and Gupta, Abhishek and Francis, Jonathan},
  booktitle = {The Thirteenth International Conference on Learning Representations},
  year      = {2025},
  url       = {https://openreview.net/forum?id=4VHiptx7xe}
}

@inproceedings{lin2025flowretrieval,
  title     = {{FlowRetrieval}: Flow-Guided Data Retrieval for Few-Shot Imitation Learning},
  author    = {Lin, Li-Heng and Cui, Yuchen and Xie, Amber and Hua, Tianyu and Sadigh, Dorsa},
  booktitle = {Proceedings of the 8th Conference on Robot Learning},
  series    = {Proceedings of Machine Learning Research},
  volume    = {270},
  pages     = {4084--4099},
  year      = {2025},
  publisher = {PMLR},
  url       = {https://proceedings.mlr.press/v270/lin25a.html}
}

@inproceedings{daras2025ambient,
 author = {Daras, Giannis and Rodriguez-Munoz, Adrian and Klivans, Adam and Torralba, Antonio and Daskalakis, Constantinos},
 booktitle = {Advances in Neural Information Processing Systems},
 doi = {10.52202/085713-1274},
 editor = {D. Belgrave and C. Zhang and H. Lin and R. Pascanu and P. Koniusz and M. Ghassemi and N. Chen},
 pages = {38064--38101},
 publisher = {Curran Associates, Inc.},
 title = {Ambient Diffusion Omni: Training Good Models with Bad Data},
 url = {https://proceedings.neurips.cc/paper_files/paper/2025/file/369d566bd6419aeaf5a02c2be971391e-Paper-Conference.pdf},
 volume = {38, Main Conference},
 year = {2025}
}

@article{pielou1966measurement,
  title={The measurement of diversity in different types of biological collections},
  author={Pielou, Evelyn C.},
  journal={Journal of Theoretical Biology},
  volume={13},
  pages={131--144},
  year={1966},
  doi={10.1016/0022-5193(66)90013-0}
}

@inproceedings{zhou2019continuity,
  title={On the continuity of rotation representations in neural networks},
  author={Zhou, Yi and Barnes, Connelly and Lu, Jingwan and Yang, Jimei and Li, Hao},
  booktitle={2019 IEEE/CVF Conference on Computer Vision and Pattern Recognition (CVPR)},
  pages={5738--5746},
  year={2019},
  organization={IEEE}
}

@inproceedings{lipman2023flow,
  title     = {Flow Matching for Generative Modeling},
  author    = {Lipman, Yaron and Chen, Ricky T. Q. and Ben-Hamu, Heli and Nickel, Maximilian and Le, Matt},
  booktitle = {International Conference on Learning Representations (ICLR)},
  year      = {2023}
}
}

\onecolumn
\appendix

\begin{center}
    {\LARGE\textbf{Supplementary Material}}
\end{center}
\vspace{-2pt}


\section{Experimental Details}
\label{sec:supp_details}

\subsection{Datasets and Evaluation}
\label{sec:supp_setup}

\paragraph{Datasets and action spaces.}
\Cref{tab:supp_tasks} summarizes the datasets, observation and action spaces, and evaluation settings for the six tasks introduced in the main paper.
Push-T uses 2-D end-effector target positions, Block Push uses 2-D target positions, and Kitchen uses 9-D joint velocity commands.
For the robomimic tasks~\cite{mandlekar2022whatmatters}, we use the proficient-human (PH) datasets with 200 demonstrations each.
Actions specify the end-effector position, 6-D rotation~\cite{zhou2019continuity}, and gripper command (10 dimensions per arm).
Low-dimensional observations include the object state and robot proprioception; image observations replace the object state with camera images and retain proprioception.

\begin{table*}[h]
\centering
\small
\setlength{\tabcolsep}{5pt}
\resizebox{\textwidth}{!}{%
\begin{tabular}{lllccccc}
\toprule
Task & Observation & Obs.\ dim & Action dim & \#Demos (train/all) & Max.\ steps & $H$ & Eval.\ episodes \\
\midrule
Push-T         & image + agent pos.  & $96^2$ + 2        & 2  & 90/206           & 300 & 16 & 200 \\
Block Push     & low-dim             & 16                & 2  & 980/1000         & 350 & 12 & 200 \\
Kitchen        & low-dim             & 60                & 9  & 581/601          & 280 & 16 & 50  \\
\midrule
Square (PH)    & low-dim             & 23                & 10 & 196/200          & 400 & 16 & 200 \\
Square (PH)    & 2 images + proprio. & 2 $\times$ $84^2$ + 9    & 10 & 196/200          & 400 & 16 & 200 \\
Tool Hang (PH) & low-dim             & 53                & 10 & 196/200          & 700 & 16 & 200 \\
Tool Hang (PH) & 2 images + proprio. & 2 $\times$ $240^2$ + 9   & 10 & 196/200          & 700 & 16 & 200 \\
Transport (PH) & low-dim             & 59                & 20 & 196/200          & 700 & 16 & 200 \\
Transport (PH) & 4 images + proprio. & 4 $\times$ $84^2$ + 18   & 20 & 196/200          & 700 & 16 & 50  \\
\bottomrule
\end{tabular}}
\caption{\textbf{Benchmark and evaluation settings.} 
Obs.\ dim and Action dim are the dimensionality of each observation frame and action step.
For image observations, Obs. dim is written as (number of cameras) × (image resolution) + proprioception dim.
\#Demos lists training and total demonstrations, and $H$ is the action prediction horizon.
Eval.\ episodes denotes the number of evaluation episodes per training seed.
Low-dim, pos., and proprio.\ denote low-dimensional, position, and proprioception, respectively.
All tasks use two observation frames and execute eight actions per policy call. 
}
\label{tab:supp_tasks}
\end{table*}

\paragraph{Evaluation protocol.}
All methods are evaluated on the same test initial states for each task. 
Sampling noise is seeded at 0, and evaluation runs 50 environments in parallel.
Episodes terminate on success or at the step limit in \cref{tab:supp_tasks}.
Unlike the original Diffusion Policy evaluation~\cite{chi2023diffusion}, we report the final checkpoint after 500 epochs, averaged over three training seeds, with standard deviations across seeds.
Therefore, the reported numbers are not directly comparable.
For image-based evaluation, all methods use the same Mesa \texttt{llvmpipe} renderer. 

\subsection{Implementation Details}
\label{sec:supp_impl}

\paragraph{Training configuration.}
VDP builds on the official Diffusion Policy implementation~\cite{chi2023diffusion}. It changes only how training targets and noise are paired. The network, noise schedule, sampler, loss and optimizer are unchanged.
We use the observation-conditioned 1-D U-Net (kernel size 5, eight GroupNorm groups) and DDPM with 100 denoising steps, the squared-cosine noise schedule, and $\epsilon$-prediction.
The image-based policy uses a separate ResNet-18 encoder per camera, trained from scratch with GroupNorm and spatial softmax. Images are randomly cropped during training and center-cropped at evaluation, from 96 × 96 to 84 × 84 on Push-T, from 84 × 84 to 76 × 76 on Square and Transport, and from 240 × 240 to 216 × 216 on Tool Hang.

\paragraph{Neighborhood construction.}
We precompute exact $K$-nearest neighbors in the Euclidean distance of a descriptor $\phi$ from the last observation frame.
For low-dimensional tasks, $\phi$ is the standardized observation.
For image-based tasks, each camera is encoded by a frozen ImageNet-pretrained ResNet-18 (resized input $112\times112$, 512-D pooled features), reduced to 32 dimensions by PCA, and whitened per camera, giving 64-D image features on Square and Tool Hang (two cameras) and 128-D on Transport (four cameras). 
We append standardized proprioception: the agent position on Push-T, and the end-effector position, quaternion, and gripper joints of each arm on the Robomimic tasks (9-D on Square and Tool Hang, 18-D on Transport). 
Each feature group is scaled by the inverse square root of its dimension.

\section{Additional Experimental Results}

\begin{table*}[t]
\centering
\small
\setlength{\tabcolsep}{4pt}
\begin{tabular}{ll c cccc ccc}
\toprule
 & & Perf. & \multicolumn{4}{c}{Multimodal states} & \multicolumn{3}{c}{Held-out states} \\
\cmidrule(lr){3-3}\cmidrule(lr){4-7}\cmidrule(l){8-10}
Task & Variant & Score & $\bar H$ & Multi-mode & Minority & Vendi & Recall & Precision & Vendi \\
\midrule
 & Diffusion Policy & 0.43{\scriptsize$\pm$0.06} & 0.03{\scriptsize$\pm$0.03} & 0.3{\scriptsize$\pm$0.6} & 0.01{\scriptsize$\pm$0.01} & 1.29{\scriptsize$\pm$0.08} & 0.00{\scriptsize$\pm$0.00} & 0.69{\scriptsize$\pm$0.01} & 1.17{\scriptsize$\pm$0.02} \\
\rowcolor{gray!15}\cellcolor{white} & \textbf{VDP (Ours)} & 0.44{\scriptsize$\pm$0.04} & 0.33{\scriptsize$\pm$0.05} & 3.7{\scriptsize$\pm$0.6} & 0.11{\scriptsize$\pm$0.02} & 2.86{\scriptsize$\pm$0.15} & 0.11{\scriptsize$\pm$0.02} & 0.71{\scriptsize$\pm$0.04} & 2.09{\scriptsize$\pm$0.03} \\
 & \quad w/o gate & 0.26{\scriptsize$\pm$0.01} & 0.45{\scriptsize$\pm$0.12} & 5.7{\scriptsize$\pm$1.5} & 0.14{\scriptsize$\pm$0.04} & 8.22{\scriptsize$\pm$1.76} & 0.35{\scriptsize$\pm$0.01} & 0.67{\scriptsize$\pm$0.02} & 4.67{\scriptsize$\pm$0.20} \\
 & \quad w/o OT & 0.42{\scriptsize$\pm$0.04} & 0.42{\scriptsize$\pm$0.05} & 5.3{\scriptsize$\pm$1.5} & 0.12{\scriptsize$\pm$0.03} & 3.79{\scriptsize$\pm$0.28} & 0.13{\scriptsize$\pm$0.01} & 0.72{\scriptsize$\pm$0.03} & 2.35{\scriptsize$\pm$0.05} \\
\multirow{-5}{*}{Push-T} & \quad fixed window & 0.48{\scriptsize$\pm$0.04} & 0.25{\scriptsize$\pm$0.09} & 2.3{\scriptsize$\pm$0.6} & 0.08{\scriptsize$\pm$0.03} & 1.95{\scriptsize$\pm$0.13} & 0.04{\scriptsize$\pm$0.01} & 0.72{\scriptsize$\pm$0.03} & 1.51{\scriptsize$\pm$0.06} \\
\midrule
 & Diffusion Policy & 0.24{\scriptsize$\pm$0.02} & 0.12{\scriptsize$\pm$0.01} & 11.0{\scriptsize$\pm$2.6} & 0.06{\scriptsize$\pm$0.01} & 1.21{\scriptsize$\pm$0.04} & 0.01{\scriptsize$\pm$0.00} & 0.88{\scriptsize$\pm$0.01} & 1.03{\scriptsize$\pm$0.00} \\
\rowcolor{gray!15}\cellcolor{white} & \textbf{VDP (Ours)} & 0.32{\scriptsize$\pm$0.05} & 0.34{\scriptsize$\pm$0.01} & 32.0{\scriptsize$\pm$2.0} & 0.18{\scriptsize$\pm$0.01} & 1.60{\scriptsize$\pm$0.02} & 0.02{\scriptsize$\pm$0.00} & 0.88{\scriptsize$\pm$0.01} & 1.11{\scriptsize$\pm$0.01} \\
 & \quad w/o gate & 0.18{\scriptsize$\pm$0.01} & 0.50{\scriptsize$\pm$0.01} & 35.7{\scriptsize$\pm$1.5} & 0.17{\scriptsize$\pm$0.01} & 9.44{\scriptsize$\pm$0.49} & 0.37{\scriptsize$\pm$0.00} & 0.58{\scriptsize$\pm$0.01} & 4.18{\scriptsize$\pm$0.05} \\
 & \quad w/o OT & 0.31{\scriptsize$\pm$0.03} & 0.38{\scriptsize$\pm$0.02} & 33.7{\scriptsize$\pm$2.5} & 0.21{\scriptsize$\pm$0.01} & 1.69{\scriptsize$\pm$0.03} & 0.03{\scriptsize$\pm$0.00} & 0.88{\scriptsize$\pm$0.00} & 1.13{\scriptsize$\pm$0.02} \\
\multirow{-5}{*}{Block Push} & \quad fixed window & 0.27{\scriptsize$\pm$0.03} & 0.32{\scriptsize$\pm$0.02} & 28.0{\scriptsize$\pm$3.6} & 0.17{\scriptsize$\pm$0.01} & 1.54{\scriptsize$\pm$0.02} & 0.01{\scriptsize$\pm$0.00} & 0.87{\scriptsize$\pm$0.01} & 1.06{\scriptsize$\pm$0.01} \\
\midrule
 & Diffusion Policy & 1.83{\scriptsize$\pm$0.20} & 0.35{\scriptsize$\pm$0.02} & 15.3{\scriptsize$\pm$1.2} & 0.14{\scriptsize$\pm$0.00} & 6.17{\scriptsize$\pm$0.04} & 0.03{\scriptsize$\pm$0.01} & 0.98{\scriptsize$\pm$0.00} & 2.10{\scriptsize$\pm$0.04} \\
\rowcolor{gray!15}\cellcolor{white} & \textbf{VDP (Ours)} & 1.97{\scriptsize$\pm$0.07} & 0.73{\scriptsize$\pm$0.00} & 31.0{\scriptsize$\pm$0.0} & 0.29{\scriptsize$\pm$0.00} & 24.40{\scriptsize$\pm$1.11} & 0.14{\scriptsize$\pm$0.01} & 0.97{\scriptsize$\pm$0.00} & 4.01{\scriptsize$\pm$0.11} \\
 & \quad w/o gate & 0.49{\scriptsize$\pm$0.14} & 0.67{\scriptsize$\pm$0.01} & 31.7{\scriptsize$\pm$0.6} & 0.26{\scriptsize$\pm$0.00} & 52.31{\scriptsize$\pm$0.25} & 0.78{\scriptsize$\pm$0.00} & 0.71{\scriptsize$\pm$0.00} & 12.84{\scriptsize$\pm$0.03} \\
 & \quad w/o OT & 1.81{\scriptsize$\pm$0.12} & 0.74{\scriptsize$\pm$0.01} & 31.3{\scriptsize$\pm$0.6} & 0.29{\scriptsize$\pm$0.00} & 24.93{\scriptsize$\pm$0.94} & 0.15{\scriptsize$\pm$0.01} & 0.98{\scriptsize$\pm$0.01} & 3.98{\scriptsize$\pm$0.13} \\
\multirow{-5}{*}{Kitchen} & \quad fixed window & 1.45{\scriptsize$\pm$0.27} & 0.70{\scriptsize$\pm$0.00} & 31.3{\scriptsize$\pm$0.6} & 0.28{\scriptsize$\pm$0.00} & 36.38{\scriptsize$\pm$1.21} & 0.43{\scriptsize$\pm$0.00} & 0.92{\scriptsize$\pm$0.00} & 7.35{\scriptsize$\pm$0.02} \\
\bottomrule
\end{tabular}
\caption{\textbf{Full ablation results on the high-multimodality tasks.}
Results are mean $\pm$ std over three seeds.
Score denotes the success rate on Push-T, the average of $p_1$ and $p_2$ on Block Push, and Avg.\ Tasks on Kitchen, following Sec.~4.2.
The diversity metrics follow Sec.~4.3.
\emph{w/o gate} retains the full action neighborhood as targets at every diffusion timestep, including the final refinement steps.
\emph{w/o OT} retains the noise-aware target gate but pairs the selected targets with independently sampled Gaussian noise instead of OT matching.
\emph{fixed window} replaces the action-adaptive gate with a shared cutoff, using all neighboring actions at $t \geq 20$ and only the anchor action at $t < 20$.
Shaded rows indicate the complete VDP method.}
\label{tab:supp_ablation}
\end{table*}

\begin{table*}[t]
\centering
\small
\setlength{\tabcolsep}{4pt}
\begin{tabular}{ll c cccc ccc}
\toprule
 & & Perf. & \multicolumn{4}{c}{Multimodal states} & \multicolumn{3}{c}{Held-out states} \\
\cmidrule(lr){3-3}\cmidrule(lr){4-7}\cmidrule(l){8-10}
Param. & Value & Score & $\bar H$ & Multi-mode & Minority & Vendi & Recall & Precision & Vendi \\
\midrule
\multicolumn{2}{l}{Diffusion Policy} & 0.43{\scriptsize$\pm$0.06} & 0.03{\scriptsize$\pm$0.03} & 0.3{\scriptsize$\pm$0.6} & 0.01{\scriptsize$\pm$0.01} & 1.29{\scriptsize$\pm$0.08} & 0.00{\scriptsize$\pm$0.00} & 0.69{\scriptsize$\pm$0.01} & 1.17{\scriptsize$\pm$0.02} \\
\midrule
 & $0.05$ & 0.42{\scriptsize$\pm$0.04} & 0.07{\scriptsize$\pm$0.04} & 1.0{\scriptsize$\pm$0.0} & 0.02{\scriptsize$\pm$0.01} & 1.57{\scriptsize$\pm$0.15} & 0.01{\scriptsize$\pm$0.00} & 0.69{\scriptsize$\pm$0.02} & 1.32{\scriptsize$\pm$0.06} \\
\rowcolor{gray!15}\cellcolor{white} & $0.5$ & 0.44{\scriptsize$\pm$0.04} & 0.33{\scriptsize$\pm$0.05} & 3.7{\scriptsize$\pm$0.6} & 0.11{\scriptsize$\pm$0.02} & 2.86{\scriptsize$\pm$0.15} & 0.11{\scriptsize$\pm$0.02} & 0.71{\scriptsize$\pm$0.04} & 2.09{\scriptsize$\pm$0.03} \\
\multirow{-3}{*}{$c$} & $2$ & 0.45{\scriptsize$\pm$0.01} & 0.37{\scriptsize$\pm$0.21} & 5.3{\scriptsize$\pm$4.0} & 0.11{\scriptsize$\pm$0.07} & 3.58{\scriptsize$\pm$0.79} & 0.16{\scriptsize$\pm$0.05} & 0.70{\scriptsize$\pm$0.02} & 2.34{\scriptsize$\pm$0.07} \\
\midrule
 & $0$ & 0.40{\scriptsize$\pm$0.02} & 0.30{\scriptsize$\pm$0.11} & 3.7{\scriptsize$\pm$1.2} & 0.10{\scriptsize$\pm$0.04} & 3.95{\scriptsize$\pm$0.65} & 0.20{\scriptsize$\pm$0.02} & 0.72{\scriptsize$\pm$0.01} & 2.67{\scriptsize$\pm$0.03} \\
\rowcolor{gray!15}\cellcolor{white} & $10$ & 0.44{\scriptsize$\pm$0.04} & 0.33{\scriptsize$\pm$0.05} & 3.7{\scriptsize$\pm$0.6} & 0.11{\scriptsize$\pm$0.02} & 2.86{\scriptsize$\pm$0.15} & 0.11{\scriptsize$\pm$0.02} & 0.71{\scriptsize$\pm$0.04} & 2.09{\scriptsize$\pm$0.03} \\
\multirow{-3}{*}{$\tau$} & $30$ & 0.43{\scriptsize$\pm$0.06} & 0.18{\scriptsize$\pm$0.11} & 2.0{\scriptsize$\pm$1.7} & 0.07{\scriptsize$\pm$0.04} & 1.65{\scriptsize$\pm$0.20} & 0.01{\scriptsize$\pm$0.01} & 0.73{\scriptsize$\pm$0.03} & 1.30{\scriptsize$\pm$0.03} \\
\midrule
 & $4$ & 0.45{\scriptsize$\pm$0.02} & 0.22{\scriptsize$\pm$0.10} & 2.3{\scriptsize$\pm$1.2} & 0.07{\scriptsize$\pm$0.04} & 2.69{\scriptsize$\pm$0.51} & 0.04{\scriptsize$\pm$0.01} & 0.72{\scriptsize$\pm$0.02} & 1.59{\scriptsize$\pm$0.04} \\
\rowcolor{gray!15}\cellcolor{white} & $8$ & 0.44{\scriptsize$\pm$0.04} & 0.33{\scriptsize$\pm$0.05} & 3.7{\scriptsize$\pm$0.6} & 0.11{\scriptsize$\pm$0.02} & 2.86{\scriptsize$\pm$0.15} & 0.11{\scriptsize$\pm$0.02} & 0.71{\scriptsize$\pm$0.04} & 2.09{\scriptsize$\pm$0.03} \\
 & $16$ & 0.39{\scriptsize$\pm$0.08} & 0.47{\scriptsize$\pm$0.15} & 6.3{\scriptsize$\pm$3.8} & 0.15{\scriptsize$\pm$0.05} & 4.41{\scriptsize$\pm$0.16} & 0.16{\scriptsize$\pm$0.03} & 0.70{\scriptsize$\pm$0.01} & 2.68{\scriptsize$\pm$0.08} \\
\multirow{-4}{*}{$K$} & $32$ & 0.34{\scriptsize$\pm$0.06} & 0.47{\scriptsize$\pm$0.12} & 5.7{\scriptsize$\pm$2.1} & 0.16{\scriptsize$\pm$0.06} & 5.64{\scriptsize$\pm$0.92} & 0.19{\scriptsize$\pm$0.02} & 0.69{\scriptsize$\pm$0.02} & 3.21{\scriptsize$\pm$0.29} \\
\bottomrule
\end{tabular}
\caption{\textbf{Full hyperparameter sensitivity results on Push-T.}
Results are mean $\pm$ std over three seeds.
We vary the gate threshold $c$, low-noise boundary $\tau$, and neighborhood size $K$ one at a time while holding the other hyperparameters at their default values, $c=0.5$, $\tau=10$, and $K=8$.
The neighborhood size $K$ includes the anchor action, and Diffusion Policy is included as the no-neighbor reference.
Score denotes the Push-T success rate, and the diversity metrics follow Sec.~4.3.
Shaded rows indicate the default VDP configuration and repeat the corresponding row from \cref{tab:supp_ablation}.}
\label{tab:supp_hparam}
\end{table*}

\subsection{Full Ablation and Hyperparameter Sensitivity Results}
\Cref{tab:supp_ablation} reports the complete performance and diversity metrics for the ablations summarized in the main paper.
Removing the gate produces broader but less precise action distributions and substantially reduces task performance, confirming the importance of excluding mismatched neighboring actions from the final refinement steps.
Removing OT matching slightly increases diversity but lowers mean task performance, and replacing the action-adaptive gate with a fixed window retains some of the diversity gains; both yield a less favorable balance between diversity and task performance.
\Cref{tab:supp_hparam} further extends the Push-T sensitivity analysis of Fig.~6: restrictive settings, such as a small $c$ or large $\tau$, reduce behavioral diversity, whereas overly large neighborhoods increase diversity at the cost of task performance.
The default setting provides a stable balance between these objectives.

\subsection{VDP with Flow Matching}
To examine whether VDP is specific to diffusion training, we apply it to Flow Matching using the same U-Net backbone as Diffusion Policy.
For the linear probability path, we define the gate using its signal-to-noise ratio and place the low-noise boundary at the same signal-to-noise ratio as in the diffusion setting.
As shown in \cref{tab:generative_policies}, VDP substantially increases behavioral diversity across all three high-multimodality tasks while maintaining comparable task performance and precision.
These results indicate that VDP's neighborhood-based supervision and noise-aware target selection extend beyond the diffusion objective used in our main experiments.

\begin{table*}[t]
\centering
\small
\setlength{\tabcolsep}{3pt}
\renewcommand{\arraystretch}{1.25}
\definecolor{oursbg}{rgb}{0.93,0.93,0.93}
\newcommand{\pmS}[1]{{\scriptsize$\pm$#1}}

\begin{NiceTabular*}{\textwidth}{@{\extracolsep{\fill}}ll c cccc ccc@{}}
\CodeBefore
  \rowcolor{oursbg}{5,7,9}
\Body
\toprule
& & & \multicolumn{4}{c}{Multimodal states}
& \multicolumn{3}{c}{Held-out states} \\
\cmidrule(lr){4-7}
\cmidrule(l){8-10}
Task & Policy & Perf.$\uparrow$
& $\bar H$ & Multi-mode & Minority & Vendi
& Recall & Precision & Vendi \\
& & & & {\scriptsize (states)} & {\scriptsize ($\le$0.5)}
& & & & \\
\midrule

Push-T
& Flow Matching
& \textbf{0.37}\pmS{0.05}
& 0.02\pmS{0.03}
& 0.3\pmS{0.6}
& 0.00\pmS{0.01}
& 1.14\pmS{0.06}
& 0.00\pmS{0.00}
& \textbf{0.73}\pmS{0.02}
& 1.06\pmS{0.01} \\
& \quad + VDP
& 0.33\pmS{0.03}
& \textbf{0.57}\pmS{0.06}
& \textbf{7.7}\pmS{1.2}
& \textbf{0.19}\pmS{0.03}
& \textbf{5.98}\pmS{0.14}
& \textbf{0.17}\pmS{0.01}
& 0.71\pmS{0.02}
& \textbf{2.89}\pmS{0.07} \\

\midrule

Block Push
& Flow Matching
& \textbf{0.16}\pmS{0.02}
& 0.12\pmS{0.01}
& 11.3\pmS{1.2}
& 0.04\pmS{0.01}
& 1.32\pmS{0.05}
& 0.01\pmS{0.00}
& \textbf{0.88}\pmS{0.01}
& 1.04\pmS{0.01} \\
& \quad + VDP
& 0.15\pmS{0.01}
& \textbf{0.53}\pmS{0.01}
& \textbf{41.3}\pmS{2.1}
& \textbf{0.24}\pmS{0.01}
& \textbf{2.60}\pmS{0.03}
& \textbf{0.08}\pmS{0.00}
& 0.86\pmS{0.00}
& \textbf{1.57}\pmS{0.02} \\

\midrule

Kitchen
& Flow Matching
& 1.60\pmS{0.37}
& 0.00\pmS{0.00}
& 0.0\pmS{0.0}
& 0.00\pmS{0.00}
& 1.25\pmS{0.01}
& 0.00\pmS{0.00}
& \textbf{0.97}\pmS{0.00}
& 1.21\pmS{0.01} \\
& \quad + VDP
& 1.60\pmS{0.10}
& \textbf{0.81}\pmS{0.00}
& \textbf{32.0}\pmS{0.0}
& \textbf{0.31}\pmS{0.00}
& \textbf{22.34}\pmS{0.26}
& \textbf{0.23}\pmS{0.00}
& 0.96\pmS{0.00}
& \textbf{5.10}\pmS{0.03} \\

\bottomrule
\end{NiceTabular*}

\caption{\textbf{VDP with Flow Matching.}
Flow Matching uses the U-Net backbone of Diffusion Policy, trains it with flow matching~\cite{lipman2023flow} along a linear probability path, and samples actions using 10 Euler steps.
VDP retains the neighborhood construction, noise-aware target gate, and OT matching used in the main experiments.
We define the gate using the signal-to-noise ratio of the linear path and place its low-noise boundary at the same signal-to-noise ratio as $\tau$ in the diffusion setting.
Perf.\ is the score on Push-T and Block Push and the number of completed subtasks on Kitchen, following Tab.~1.
The diversity metrics follow Tab.~2.
Bold marks the better result within each pair, and results are mean $\pm$ std over three seeds.}
\label{tab:generative_policies}
\end{table*}

\subsection{Success Rates for Individual Modes}
\label{sec:supp_mode_success}
A policy that recovers more modes is useful only if it also executes them well.
We therefore measure the closed-loop success of each mode on Push-T, Block Push and Kitchen in \cref{tab:supp_mode_success}.
Rollouts from the same initial state differ only in the diffusion noise, so on Push-T and Block Push we compare the modes within each initial state.

On Push-T, random test states rarely admit two modes.
We therefore use the 12 symmetric states of Sec.~4.3 and run 50 rollouts from each.
The mode of a rollout is the side of its first predicted action chunk, taken before any action is executed.
Diffusion Policy sends all decided rollouts to one side at most states, so 86\% of its rollouts fall in the one-mode group.
Its few minority rollouts come mostly from a single state, so their success rate says little about the mode itself.
VDP produces both sides at most states, and its minority rollouts succeed less often than its majority rollouts.
We test this gap on the 13 pairs of state and seed where each side appears at least 5 times.
Minority rollouts succeed less often at 9 of these 13 pairs, with 0.18 against 0.26 when pooled, but the gap is not statistically significant.
Over all symmetric states, both policies reach a similar success rate, 0.34 for Diffusion Policy and 0.33 for VDP.

On Block Push, the mode of a rollout is the block that the robot pushes first.
At most initial states, Diffusion Policy pushes the same block in all 8 rollouts.
Its rare minority rollouts reach $p_1$ of 0.28, against 0.44 for its majority rollouts.
VDP pushes the minority block in 14\% of its rollouts, and these rollouts reach $p_1$ of 0.42, on par with 0.38 for its majority rollouts.

On Kitchen, every rollout starts from the same initial state, and its mode is the first subtask it completes.
Diffusion Policy starts with the kettle in 80\% of its rollouts, while VDP starts with the microwave and with the kettle about equally often.
Within each mode, the two policies complete a similar number of targets, so the recovered modes do not come at a lower execution quality.
For both policies, the microwave mode, which most demonstrations follow, completes the most targets.
VDP also starts with the bottom burner in 4\% of its rollouts, which Diffusion Policy never does.
These rollouts complete only this target.
They continue with the top burner and the cabinets, as about half of the demonstrations of this mode do, and none of these is a kitchen-mixed target.
VDP leaves 4.7\% of its rollouts without any completed subtask, against 1.3\% for Diffusion Policy.

\begin{table*}[t]
\centering
\footnotesize
\setlength{\tabcolsep}{3pt}
\begin{tabular}[t]{llcc}
\toprule
\multicolumn{4}{c}{\textit{Push-T}} \\
Mode & Method & Share & Success \\
\midrule
one mode  & DP  & 0.86 & 0.33 \\
          & VDP & 0.31 & \textbf{0.50} \\
\addlinespace[3.9pt]
majority  & DP  & 0.07 & \textbf{0.48} \\
          & VDP & 0.47 & 0.28 \\
\addlinespace[3.9pt]
balanced  & DP  & 0.00 & --   \\
          & VDP & 0.00 & --   \\
\addlinespace[3.9pt]
minority  & DP  & 0.01 & \textbf{0.53} \\
          & VDP & 0.09 & 0.20 \\
\addlinespace[3.9pt]
undecided & DP  & 0.06 & 0.17 \\
          & VDP & 0.13 & 0.17 \\
\bottomrule
\end{tabular}\hfill
\begin{tabular}[t]{llcccc}
\toprule
\multicolumn{6}{c}{\textit{Block Push}} \\
Mode & Method & Share & $p_1$ & $p_2$ & Score \\
\midrule
one mode  & DP  & 0.77 & 0.39 & 0.14 & 0.26 \\
          & VDP & 0.30 & \textbf{0.48} & \textbf{0.18} & \textbf{0.33} \\
\addlinespace[11.5pt]
majority  & DP  & 0.18 & \textbf{0.44} & \textbf{0.16} & \textbf{0.30} \\
          & VDP & 0.41 & 0.38 & 0.15 & 0.26 \\
\addlinespace[11.5pt]
balanced  & DP  & 0.01 & 0.13 & 0.00 & 0.06 \\
          & VDP & 0.15 & \textbf{0.43} & \textbf{0.18} & \textbf{0.30} \\
\addlinespace[11.5pt]
minority  & DP  & 0.05 & 0.28 & 0.10 & 0.19 \\
          & VDP & 0.14 & \textbf{0.42} & \textbf{0.15} & \textbf{0.28} \\
\bottomrule
\end{tabular}\hfill
\begin{tabular}[t]{llcccc}
\toprule
\multicolumn{6}{c}{\textit{Kitchen}} \\
First subtask & Method & Share & Tasks & $p_2$ & $p_3$ \\
\midrule
microwave     & Demos & 0.61 & 2.54 & 1.00 & 0.54 \\
              & DP    & 0.18 & \textbf{2.17} & \textbf{0.88} & \textbf{0.29} \\
              & VDP   & 0.46 & 2.11 & \textbf{0.88} & 0.23 \\
\addlinespace[2pt]
kettle        & Demos & 0.30 & 2.39 & 1.00 & 0.39 \\
              & DP    & 0.80 & 1.78 & 0.70 & 0.08 \\
              & VDP   & 0.46 & \textbf{1.89} & \textbf{0.77} & \textbf{0.12} \\
\addlinespace[2pt]
bottom burner & Demos & 0.09 & 1.48 & 0.48 & 0.00 \\
              & DP    & 0.00 & --   & --   & --   \\
              & VDP   & 0.04 & 1.00 & 0.00 & 0.00 \\
\addlinespace[2pt]
none          & DP    & 0.01 & 0.00 & 0.00 & 0.00 \\
              & VDP   & 0.05 & 0.04 & 0.00 & 0.00 \\
\bottomrule
\end{tabular}
\caption{\textbf{Success by mode.}
Push-T uses the 12 symmetric states of Sec.~4.3, Block Push the first 50 test initial states, and Kitchen 200 rollouts from its single initial state.
On Push-T and Block Push, each rollout is grouped by how many rollouts from its initial state share its mode.
One mode means that every rollout from that initial state shares its mode.
Majority and minority mean that more or fewer than half of them do, and balanced means that exactly half do.
Undecided Push-T rollouts have a first chunk near the symmetry axis.
Share is the fraction of each policy's rollouts in each row.
Score is the average of $p_1$ and $p_2$.
Tasks is the mean number of completed kitchen-mixed targets, and $p_n$ is the share of rollouts that complete at least $n$ of them.
Demos rows count the targets each of the 601 demonstrations completes within 280 steps.
All rollouts are averaged over three seeds, and bold marks the better of DP and VDP within each mode.
Initial states and rollout counts differ from Tab.~1, so the scores are not directly comparable.}

\label{tab:supp_mode_success}
\end{table*}

\section{Further Analysis}

\subsection{Noise-Aware Gate Behavior across Diffusion Timesteps}

\label{sec:supp_gate}

\begin{figure*}[t]
  \centering
  \includegraphics[width=\textwidth]{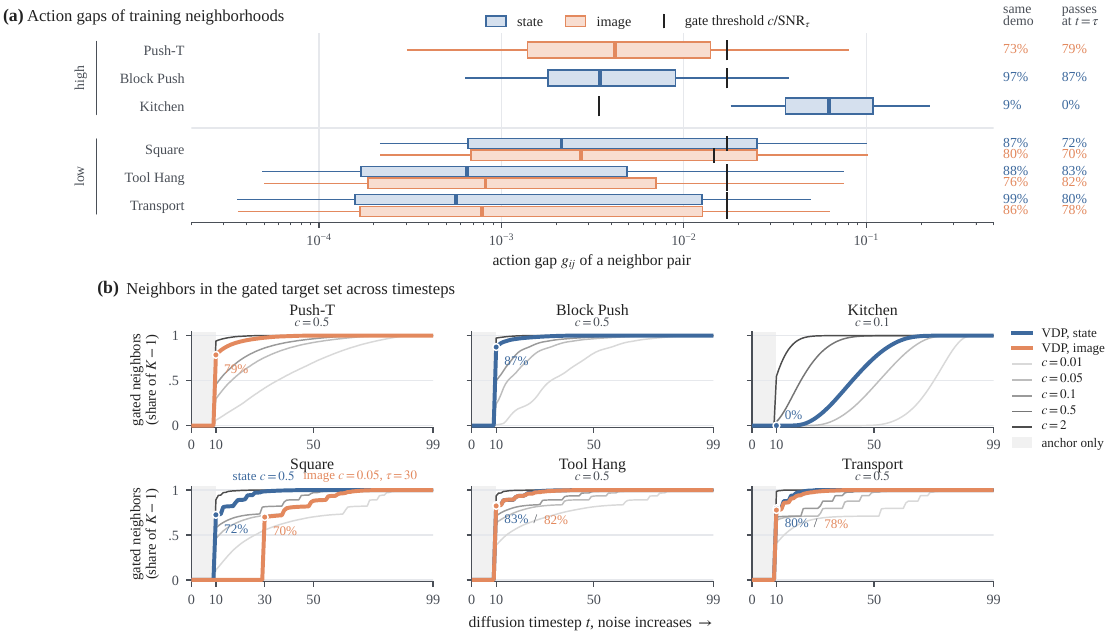}
  \caption{\textbf{Noise-aware gate on the training neighborhoods.}
  \textbf{(a) Action gaps.} Each box shows the action gap $g_{ij}=\|a_j-a_i\|_2^2/d$ over all anchor and neighbor pairs of a task, with the interquartile range as the box, the median as the bar, and the 5th and 95th percentiles as the whiskers.
  The black tick marks the threshold $c/\mathrm{SNR}_\tau$, and pairs to its left pass the gate already at $t=\tau$.
  The right columns give the share of neighbors from the same demonstration as the anchor and the share that passes the gate at $t=\tau$.
  \textbf{(b) Gated neighbors.} Share of the $K-1$ neighbors in the gated target set $\mathcal{G}_i(t)$ at each timestep.
  Thick lines use the $c$ and $\tau$ of VDP for each task and observation type, and the dot marks $t=\tau$.
  Thin gray lines use other values of $c$ with the same $\tau$, for image observations on Push-T and state observations on the other tasks.
  Below $\tau$ the gated target set holds only the anchor.}
  \label{fig:supp_gate}
\end{figure*}

The gate of Eq.~(5) decides at every timestep which neighbors of an anchor serve as training targets.
We analyze these decisions directly from the precomputed training neighborhoods of each task, without training additional policies.
For an anchor $a_i$ and a neighbor $a_j$, we write $g_{ij}=\|a_j-a_i\|_2^2/d$ for their action gap, so the gate score of Eq.~(4) is $s_{ij}(t)=\mathrm{SNR}_t\,g_{ij}$.
Since $\mathrm{SNR}_t$ decreases with $t$, a neighbor enters the gated target set at the first timestep $t\geq\tau$ with $\mathrm{SNR}_t\leq c/g_{ij}$ and stays in it at all noisier timesteps.
\Cref{fig:supp_gate} (a) shows the distribution of $g_{ij}$ on each task, and \cref{fig:supp_gate} (b) shows how many neighbors the gate admits at each timestep.
Both use the neighborhoods, $c$, and $\tau$ of the main experiments.

\paragraph{Action gaps differ by an order of magnitude across tasks.}
On every task except Kitchen, the median gap lies between 0.0006 and 0.004, and 73\% to 99\% of the neighbors come from the same demonstration as the anchor.
Most neighbors on these tasks are thus the anchor's own chunk a few steps earlier or later.
Kitchen has a median gap of 0.062, which is 15 to 110 times larger than on the other tasks, and only 9\% of its neighbors come from the same demonstration.
Its neighbors are mostly chunks of other demonstrations, which may continue the task in a different order.

\paragraph{Roles of $\tau$ and $c$ in neighbor admission.}
The boundary $\tau$ sets the earliest timestep at which a neighbor may enter, while $c$ determines the effective action-gap threshold at each subsequent timestep.
On Push-T and Block Push, the effective threshold $c/\mathrm{SNR}_{\tau}$ already exceeds most action gaps, so 79\% and 87\% of the neighbors pass the gate at $t=\tau$, respectively.
Close neighbors, which often come from the same demonstration, therefore enter as soon as $\tau$ allows, whereas neighbors with larger action gaps are delayed until noisier timesteps.
On Push-T, half of the neighbors from other demonstrations enter by $t=10$, and 90\% enter by $t=28$.

Kitchen behaves differently.
With $c=0.1$, no neighbor passes the gate at $t=\tau$; the median entry timestep is $t=42$, and 90\% of the neighbors from other demonstrations enter by $t=58$.
The smaller threshold therefore restricts the more distant Kitchen neighbors to noisier portions of the diffusion process.
With $c=0.5$, the median entry timestep would move to $t=20$, motivating the smaller $c$ used for Kitchen.

\paragraph{Neighbors on low-multimodality tasks.}
On Square, Tool Hang, and Transport, 76\% to 99\% of the neighbors come from the same demonstration, and 70\% to 83\% pass the gate at $t=\tau$.
VDP therefore augments these tasks mainly with small temporal shifts of the anchor trajectory while reserving the final $t<\tau$ refinement steps for the anchor itself.
This behavior is consistent with VDP matching or exceeding Diffusion Policy on these tasks in Tab.~1.
The admission curves of these tasks rise in steps because the gripper command is binary.
After normalization it takes the values $-1$ and $1$, so each step at which two chunks disagree on the gripper adds exactly $4/d$ to $g_{ij}$.
Between 16\% and 32\% of the pairs have a gap of at least $4/d$, and on Square and Transport the 75th percentile of the gap equals this value.
Pairs that disagree on more gripper steps enter the gated target set at successively noisier timesteps.
Neighbors defined by image observations have gaps close to those defined by states on all three tasks.
On Square with image observations, VDP uses $c=0.05$ and $\tau=30$.
This setting delays the earliest possible admission of any neighbor to $t=30$, at which 70\% of the neighbors pass the gate, close to the 72\% admitted by the state-based setting at $t=10$.

\paragraph{Effect of the threshold.}
The thin lines in \cref{fig:supp_gate} vary $c$ from 0.01 to 2.
On Push-T, lowering $c$ from 0.5 to 0.05 moves the median entry timestep of neighbors from other demonstrations from $t=10$ to $t=31$, and 10\% of them enter only after $t=63$.
With $c=2$, the gate admits 89\% to 98\% of the neighbors at $t=\tau$ on every task except Kitchen.
The threshold then largely ceases to separate close from distant neighbors, leaving $\tau$ as the dominant control on target admission.
In this regime, the diversity of the policy varies widely across seeds in Fig.~6.
Because the action-gap distribution depends only on the demonstrations and their retrieved neighborhoods, it can provide an offline indication of gate selectivity before training.
However, the gap distribution alone does not determine the appropriate $c$; the required selectivity also depends on the precision required by the task, as in Square with image observations.

\begin{figure*}[t]
  \centering
  \begin{subfigure}{\textwidth}
    \centering
    \includegraphics[width=\textwidth]
      {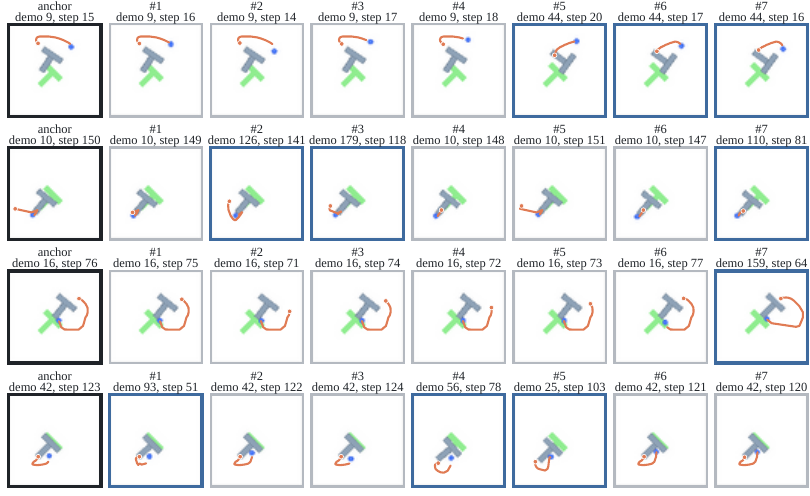}
    \caption{Push-T}
    \label{fig:supp_nbrs_pusht}
  \end{subfigure}

  \vspace{6pt}

  \begin{subfigure}{\textwidth}
    \centering
    \includegraphics[width=\textwidth]
      {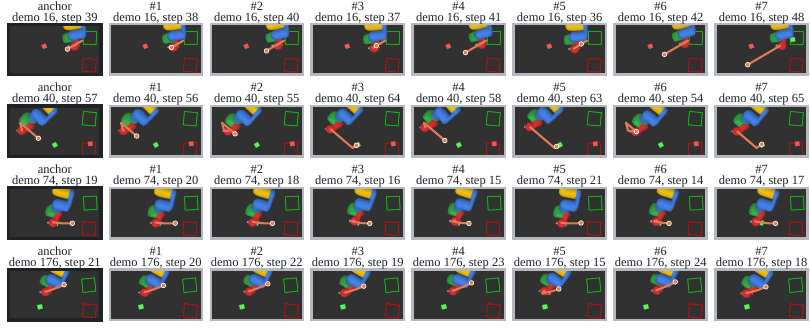}
    \caption{Block Push}
    \label{fig:supp_nbrs_blockpush}
  \end{subfigure}

  \caption{\textbf{Retrieved neighborhoods for random anchors on Push-T and Block Push.}
Each row shows an anchor and its seven nearest neighbors ordered by distance, with their action chunks in orange.
Black, blue, and gray borders mark the anchor, neighbors from other demonstrations, and neighbors from the same demonstration.}
  \label{fig:supp_nbrs_1}
\end{figure*}

\begin{figure*}[t]
  \centering
  \includegraphics[width=\textwidth]
    {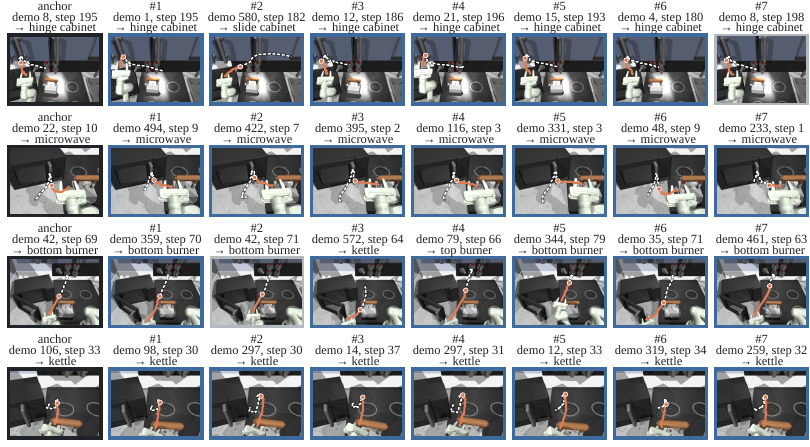}

  \caption{\textbf{Retrieved neighborhoods for random anchors on Kitchen.}
The layout follows \cref{fig:supp_nbrs_1}, and the label above each frame names the subtask that its action chunk proceeds toward.}
  \label{fig:supp_nbrs_2}
\end{figure*}

\subsection{Neighborhood Visualization}
\label{sec:neighborhood_visualization}
\Cref{fig:supp_nbrs_1,fig:supp_nbrs_2} visualize the neighborhoods retrieved for randomly selected anchors on Push-T, Block Push, and Kitchen.
Neighbors are retrieved in the descriptor space $\phi(o)$ of Sec.~3.2.
Block Push and Kitchen use state observations, so their rendered frames serve only for visualization.

Across the three tasks, the retrieved samples preserve the task-relevant scene configuration.
On Push-T and Kitchen, some neighbors come from different demonstrations that visit similar observations, and their actions can follow different continuations.
On Block Push, most neighbors are temporally adjacent samples from the same demonstration, consistent with the 97\% same-demonstration share in \cref{fig:supp_gate}.
These neighbors allow an anchor to access alternative actions observed under comparable conditions.
The noise-aware gate subsequently determines at which diffusion timesteps each retrieved action is sufficiently compatible to serve as a target.

\FloatBarrier
\section{Limitations and Future Work}

VDP assumes that demonstrations with nearby observations provide potentially compatible action targets.
Although the noise-aware gate filters retrieved actions according to their discrepancy from the anchor action, fixed observation and action distances may not fully capture compatibility under perceptual aliasing, partial observability, or contact-sensitive dynamics.
An important direction for future work is therefore to learn a task-aware compatibility metric, potentially using observation histories or predicted state transitions, and to replace the globally fixed gate parameters with observation- and action-adaptive thresholds.

VDP is also limited by the coverage of the original demonstrations: it can expose alternative behaviors already present in the dataset but cannot recover behaviors that were never demonstrated.
Combining VDP with active demonstration collection could allow the policy to identify observations with insufficient behavioral coverage and request additional actions only where they are most useful.
Finally, our experiments are limited to simulated environments.
Future work should evaluate the method under real-world perception and dynamics errors and investigate scalable or online neighborhood construction for substantially larger demonstration datasets.

\end{document}